\documentclass[lettersize,journal,twoside]{IEEEtran}
\usepackage{amsmath,amsfonts}
\usepackage{algorithmic}
\usepackage{algorithm}
\usepackage{array}
\usepackage[caption=false,font=normalsize,labelfont=sf,textfont=sf]{subfig}
\usepackage{textcomp}
\usepackage{stfloats}
\usepackage{url}
\usepackage{verbatim}
\usepackage{graphicx}
\usepackage{etoolbox}
\usepackage[table]{xcolor}
\usepackage[nocompress]{cite}
\usepackage[
    colorlinks=true,
    citecolor=blue,
    linkcolor=blue,
    urlcolor=blue
]{hyperref}

\usepackage{booktabs}
\usepackage{multirow} 

\begin{document}
\bstctlcite{IEEEexample:BSTcontrol}
\title{FuturePS: Source-Level Causal Patch Sampler for Efficient Active Video Perception}

\author{Huixing~Zhu\textsuperscript{1},
        Yuhan~Bao\textsuperscript{1},
        Hao~Shi\textsuperscript{1,2},
        and~Kaiwei~Wang\textsuperscript{1,3,\ensuremath{\dagger}}%
\thanks{This work was supported by the ``Pioneer'' and ``Leading Goose'' R\&D Program of Zhejiang (Grant No. 2026LDC01008(JT)).}
\thanks{\textsuperscript{1}H. Zhu, Y. Bao, H. Shi, and K. Wang
are with the National Research Center for Optical
Instrumentation, Zhejiang University,
Hangzhou 310027, China
(e-mail: 22530052@zju.edu.cn;
yhbao@zju.edu.cn;
haoshi@zju.edu.cn;
wangkaiwei@zju.edu.cn).}%
\thanks{\textsuperscript{2}H. Shi is also with the Ant Group
Company Ltd., Hangzhou 310013, China
(e-mail: sh531467@antgroup.com).}%
\thanks{\textsuperscript{3}K. Wang is also with the Central
Research Institute of Sunny Optical Technology,
Hangzhou 315400, China.}%
\thanks{\textsuperscript{\ensuremath{\dagger}}Corresponding author: Kaiwei Wang.}%
\thanks{This work has been submitted to the IEEE for possible publication.
Copyright may be transferred without notice, after which this version may
no longer be accessible.}%
}

\maketitle

\begin{abstract}
Streaming video perception is increasingly important for smart consumer devices, including wearable assistants and networked cameras. However, conventional video pipelines densely capture and process redundant visual information, incurring substantial sensing, computational, and transmission overhead.
To address this limitation, we introduce \textbf{FuturePS}, a lightweight causal patch sampler that couples sparse video acquisition with downstream visual understanding. At each decision timestep, FuturePS obtains a sparse preview of the incoming video and combines observed changes with historical visual feature memory to identify informative patches for subsequent acquisition. This enables fine-grained, task-driven sampling under strict acquisition causality.
Remarkably, experimental results demonstrate the effectiveness and generalization of FuturePS. On Something-Something v2, FuturePS retains 97.6\% of full-token accuracy with VideoMAE at a patch drop ratio of 70\%, while reducing FLOPs by 73.8\%. Besides, it retains 98.6\% of full-token accuracy with Qwen2.5-VL-3B at a patch drop ratio of 80\% on VideoMME, while achieving a 6.77$\times$ speedup in LLM prefill. Furthermore, the integration with an active sparse video capture system further validates the feasibility of a unified pipeline from sparse video acquisition to downstream sparse video understanding, where the token drop ratio directly translates into actual transmission bandwidth savings, moving towards an active perception paradigm.
\end{abstract}


% Intro
\section{Introduction}
\IEEEPARstart{S}{treaming} video plays an important role in smart consumer devices and connected camera systems. Wearable assistants capture daily activities for later retrieval~\cite{yang2025egolife}, while networked cameras support traffic monitoring and infrastructure inspection~\cite{gong2026wireless}. These applications require continuous observation, even though much of the visual content remains redundant across successive frames~\cite{choudhury2024don}. Conventional video understanding models typically process densely sampled frames as large numbers of visual tokens, imposing substantial computational overhead~\cite{rao2021dynamicvit,liang2022not}. Meanwhile, dense acquisition also increases sensor readout~\cite{xiao2026policy} and video transmission demands, further challenging resource-constrained edge devices.
To improve efficiency, visual semantic communication reduces transmission overhead by encoding task-relevant information~\cite{wan2024semantic,lokumarambage2026edge}, while visual token compression reduces the computational burden of downstream models~\cite{rao2021dynamicvit,liang2022not,bolya2022token,ryoo2021tokenlearner,yang2025topv,yang2025visionzip}. Related efforts further explore efficient token processing on edge devices~\cite{li2024tokenTracking} and feature quantization for edge--cloud transmission~\cite{cui2026edgecloud}. 
However, these approaches primarily optimize visual information after acquisition, leaving redundancy at the capture stage largely unaddressed.
Previous work in compressive imaging has demonstrated that hardware-compressed measurements can support low-level reconstruction~\cite{yuan2021snapshot}, suggesting that visual redundancy can indeed be mitigated during acquisition. This motivates a closer integration of capture and perception.
\textbf{We therefore ask: Can a unified paradigm of compressed acquisition and understanding achieve high-level perception using only a fraction of the raw information?}

A promising direction is to draw inspiration from the human visual system, where selective information acquisition and perceptual processing are tightly coordinated.
Conventional visual models, however, typically process dense frames uniformly, regardless of the varying relevance of spatial regions to downstream tasks~\cite{wang2025emulating}. 
In contrast, the human vision system\cite{henderson2017meaning, hanning2023dissociable, sperling1978attention, moore2003selective, wolfe2017five, zhang2025distinct} enables efficient understanding of complex environments by selectively acquiring detailed information from relevant regions and integrating visual evidence in successive fixations to guide perception and behavior.
Inspired by this principle, recent studies have explored gaze-guided token selection~\cite {kockwelp2025human}, adaptive sequential processing~\cite{wang2025emulating} and foveated visual sampling under limited pixel budgets~\cite{gizdov2025seeing}.
However, their key limitation is that they decide what to process only after the visual data have already been captured, rather than dynamically deciding what to sense next during acquisition. To truly realize human-vision-inspired selective perception, adaptive selection must therefore be moved from backend processing to frontend acquisition.

Programmable sensing hardware offers a practical means to extend adaptive selection to the acquisition stage, enabling spatially selective capture that can be dynamically reconfigured over time.
Bio-inspired sensors such as event cameras demonstrate the feasibility of sensor-level selectivity by asynchronously reporting local changes in log intensity rather than reading out dense frames at fixed intervals~\cite{gallego2020event}. 
While such sensing is inherently driven by intensity changes, recent advances in computational imaging~\cite{mait2018computational} have combined event-based sensors with programmable optical modulation, enabling active control over visual information acquisition. These approaches encode scene intensity into synchronous or asynchronous event streams to recover high-fidelity grayscale images or videos~\cite{bao2024temporal,baoAsynchronousTemporalMapping2026}. However, their primary objective remains the reconstruction of complete visual content, potentially reintroducing substantial redundancy for downstream video understanding. Moving beyond reconstruction therefore calls for task-driven selective acquisition, where sensing resources are allocated to regions most relevant to high-level perception. This shift introduces a fundamental causal challenge: the importance of a region must be estimated before its visual content is fully observed. In dynamic scenes, informative regions may move or emerge beyond previously observed locations, making decisions based solely on historical observations insufficient. Bridging programmable sensing and efficient video understanding therefore requires an online, causal sampling policy that determines what to acquire from limited observations while preserving task-relevant spatial and temporal evidence.

\begin{figure*}[t!]     
  \centering           
  \includegraphics[width=\textwidth]{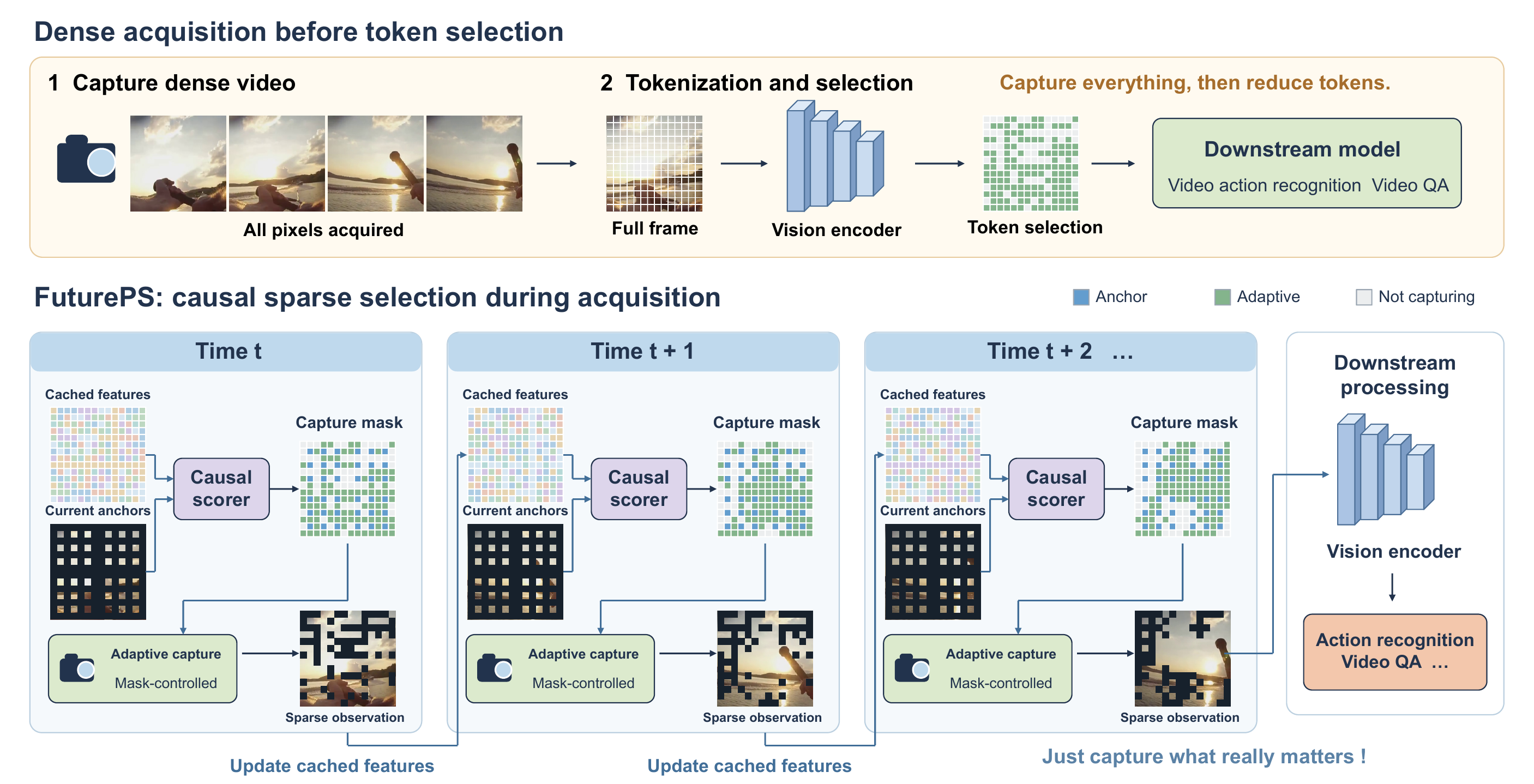}
  \caption{\textbf{Comparison of two video perception pipelines.} Traditional pipelines decouple video capture and understanding. In contrast, we propose \textbf{FuturePS}, which integrates with a sparse visual capture system to enable an active, step-by-step decision-making pipeline.}
  \label{fig:teaser}
\end{figure*}

\begin{figure*}[t]
  \centering
  \includegraphics[width=0.95\textwidth]{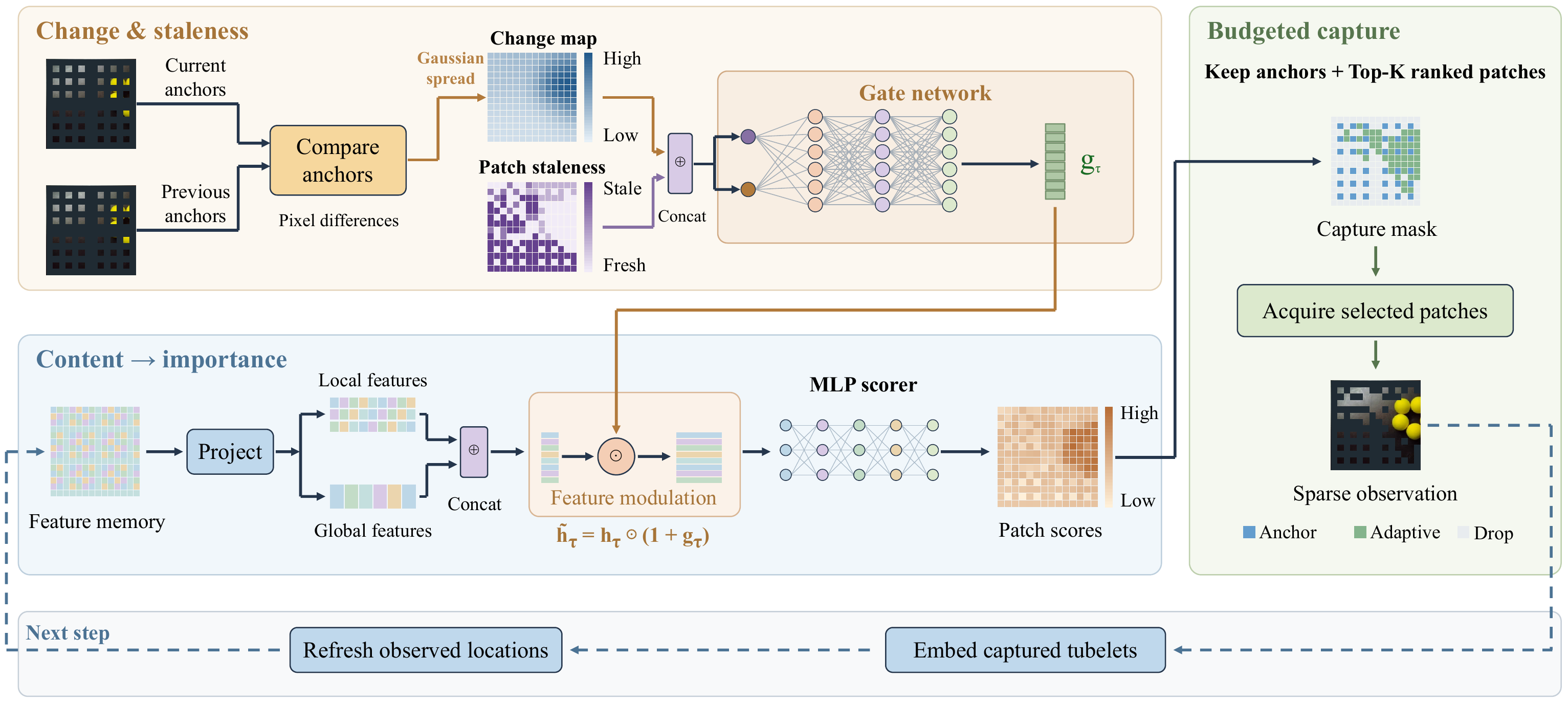}
  \caption{Overview of the FuturePS framework. At every decisive timestep $\tau$, FuturePS merges visual information from historical timesteps and takes a coarse preview at some preset anchor patches from this timestep, which includes local visual content updating and frame-level motion cue sensing, then predicts per-patch importance to decide which remaining patches should be captured in this timestep.}
  \label{fig:method}
\end{figure*}

%%% With teaser
To address this problem, this paper proposes \textbf{FuturePS}, a lightweight causal patch sampling framework tightly integrated with an active video capture platform to enable causal decision-making under active sensing. 
Specifically, we propose a \textbf{coarse-to-fine, step-by-step video perception pipeline}. As shown in Figure \ref{fig:teaser} and Figure \ref{fig:method}, at every decisive timestep, the sampler merges visual information from historical cached features and takes a coarse preview at some preset anchor patches from the upcoming frame, updates visual features, then predicts per-patch importance scores to determine which remaining patches to capture in this timestep.
This architecture thus achieves true on-the-fly, causally valid sensing decisions while imposing only a tiny parameter and compute footprint relative to the vision encoder backbone. 
Beyond algorithmic design, FuturePS is further deployed within a hardware–software co-designed pipeline on an adaptive video capture platform, forming a closed-loop perception system that translates causal sampling decisions into practical system-level benefits.
To summarize, our contributions are as follows: 
\begin{itemize}
    \item \textbf{Causal acquisition formulation:}
    We formulate causal video patch sampling as the problem of deciding what to acquire from partial observations while preserving task accuracy. This formulation balances acquisition efficiency and task performance, addressing the need to reduce visual redundancy at the stage of capture.
    \item \textbf{Edge-oriented lightweight causal sampler:}
    We propose FuturePS, a lightweight module specially designed for step-by-step causal patch selection. Extensive evaluations demonstrate that FuturePS achieves a competitive accuracy–efficiency trade-off on two main downstream video tasks. The efficiency experiments also show that FuturePS aligns with the computing and bandwidth limitations of modern edge consumer devices and supports resource-constrained, scalable edge deployment. 
    \item \textbf{Active-imaging hardware integration:}
    We further integrate FuturePS with an active imaging system to demonstrate its practical compatibility with real-world video capture hardware, validating the feasibility of a sparse video acquisition and understanding pipeline.
\end{itemize}

% Related Work
\section{Related work}
\subsection{Visual Token Compression}
Vision Transformers (ViTs) \cite{dosovitskiy2020image} split visual inputs into patches and embed them as tokens for transformer processing \cite{vaswani2017attention}. However, high-resolution images and long videos can generate excessive visual tokens, leading to substantial computation and latency. 
Existing studies \cite{liang2022not,ryoo2021tokenlearner,yang2025visionthink,chen2024image} reveal substantial redundancy in visual token representations, motivating dynamic pruning, merging, and aggregation strategies \cite{rao2021dynamicvit,liang2022not,bolya2022token,ryoo2021tokenlearner}.
Prior work reduces such redundancy mainly by selecting informative input patches or by pruning/merging redundant tokens within transformer layers.
For visual patch selection, Park et al. \cite{park2022k} leverage K-Center clustering \cite{gonzalez1985clustering} to iteratively select spatially and visually diverse patches. Choudhury et al. \cite{choudhury2024don} prune patches according to temporal pixel differences. Hu et al. \cite{hu2025sampl} train an attention-supervised predictor to estimate patch importance for keep/drop decisions.
Another line of work focuses on visual token compression inside transformer architectures. Early methods mainly target image classification \cite{deng2009imagenet} and video action recognition \cite{goyal2017something,kay2017kinetics,soomro2012ucf101}. More recently, multimodal large language models (MLLMs) \cite{liu2023visual, li2024llava, bai2025qwen3, bai2025qwen25vl, bai2023qwen} have further amplified this efficiency challenge \cite{shao2025tokens}, prompting a growing number of token reduction methods for video understanding \cite{li2024videochat,liu2025hybrid,yang2025topv,yang2025visionzip,ren2024timechat}.
For resource-constrained edge consumer devices, token compression lowers the local inference cost of vision transformers~\cite{li2024tokenTracking}. In cloud-assisted inference, devices can further prune and quantize visual features before transmission to reduce uplink traffic~\cite{cui2026edgecloud}.
Different from these approaches, FuturePS performs patch selection directly during visual capture, predicting which regions should be acquired before dense acquisition is completed. This enables earlier redundancy reduction in the visual pipeline without requiring global features from all visual inputs.

\subsection{Human-inspired Active Visual Perception} 
The human visual system provides an important inspiration for efficient perception through selective attention and sequential information gathering.
Drawing on these principles, Gizdov et al.~\cite{gizdov2025seeing} use foveated sampling to allocate a limited pixel budget, while Wang et al.~\cite{wang2025emulating} use a coarse-to-fine observation to guide visual processing. Related ideas also appear in the consumer electronics domain, where VR headsets concentrate rendering detail
around the user's gaze~\cite{patney2016foveated} and video encoders allocate more bits to visually salient regions~\cite{sun2022perceptual}.
However, these methods focus on adaptive selection from pre-acquired visual inputs, rather than integrating sampling decisions into the sensing process itself.

\subsection{Computational Imaging and Active Visual Acquisition}
Advances in computational imaging have enabled visual information to be selectively encoded and acquired at the sensing stage. Snapshot compressive imaging employs optical coding to capture high-dimensional visual signals through compressed measurements, followed by computational reconstruction~\cite{yuan2021snapshot}. Event cameras~\cite{gallego2020event} offer another sensing paradigm by asynchronously recording local brightness changes rather than producing dense frames at fixed intervals. 
Active modulation imaging further combines programmable optical modulation with event-based sensing to encode scene information into controlled event stream responses, enabling high-fidelity image and video reconstruction~\cite{bao2024temporal,baoAsynchronousTemporalMapping2026}.
However, these approaches focus on reconstructing complete visual content, potentially retaining redundancy unnecessary for downstream tasks. In contrast, task-driven active acquisition reads out only the regions selected for the downstream task, which is particularly relevant to consumer devices that must process visual input under tight readout and compute budgets. For AR/VR eye tracking, BlissCam~\cite{feng2024blisscam} samples pixels sparsely at the sensor, reducing both readout traffic and tracking workload. Xiao et al.~\cite{xiao2026policy} use a dual-stream camera to keep a low-resolution view of the scene while directing high-resolution readout to a task-relevant region. FuturePS operates at the patch level, where a sparse preview and prior observations guide the acquisition of spatially distributed patches for video tasks.

% Method
\section{METHOD}
\subsection{Overview}
The goal of the FuturePS framework is to enable task-driven sparse video acquisition by identifying informative patches under strict causal constraints.
As illustrated in Figure~\ref{fig:method}, FuturePS operates in three steps at each timestep $\tau$.
\textbf{Step 1 Coarse Preview:} a small set of uniformly distributed anchor patches is first captured from the incoming frame, providing fresh visual evidence and motion cues while the remaining regions are represented by cached memory.
\textbf{Step 2 Importance Scoring:} anchor-derived motion and patch staleness modulate the local and global memory context, from which a lightweight scorer predicts the importance of every patch.
\textbf{Step 3 Causal Mask Generation:} the highest-scoring patches are combined with the preset anchors under the token budget to form the capturing mask.
We first formulate this causal sampling task, and then describe the FuturePS module following the above decision flow in detail.
\subsection{Problem Formulation}\label{section_3_1}
Let a video clip be denoted as $V=\{f_1,\dots,f_T\}$ with spatial resolution $H\times W$. The standard tokenization scheme segments $ V$ into a set of uniformly sized, non-overlapping patches using a tubelet size $t$ and spatial patch size $(h,w)$, yielding \(N = \frac{T}{t}\cdot\frac{H}{h}\cdot\frac{W}{w}\) tokens.
We define basic temporal decision steps $\tau \in \{1,\dots,T/t\}$, and the number of spatial tokens per step as \(N_s = \frac{H}{h}\cdot\frac{W}{w}\).

Conventional video capturing and understanding pipelines follow a \textbf{passive sensing} paradigm: they capture $V$ densely, and any token pruning takes place after the video model embeds the captured patches. In contrast, we consider \textbf{active visual acquisition}. At each timestep $\tau$, the model selects which regions to capture at the next step. Let $m_\tau \in \{0,1\}^{N_s}$ denote the binary capturing mask, and $\mathcal{B}_\tau$ the remaining token budget. The task policy satisfies:
\begin{equation}
m_{\tau+1} = \pi_\theta(\mathcal{H}_\tau), \quad \|m_{\tau+1}\|_0 \le \mathcal{B}_\tau,
\end{equation}
where $\mathcal{H}_\tau$ contains only causally available information up to step $\tau$.
A key constraint is \textbf{causality}: tokens not selected at step $\tau+1$ are never observed and thus cannot influence future decisions. 
Predicting the entire mask solely from $\mathcal{H}_\tau$ is difficult because motion or newly visible content at step $\tau+1$ may alter which regions are informative. FuturePS therefore adopts a two-stage approximation. At the beginning of step $\tau+1$, the capture system first reads a sparse preview $P_{\tau+1}$ at fixed anchor locations $\mathcal{A}$. The sampler then uses this preview together with $\mathcal{H}_\tau$ to select the remaining locations:
\begin{equation}
\label{eq:two_stage_acquisition}
\mathcal{R}_{\tau+1} = \pi_\theta(\mathcal{H}_\tau,P_{\tau+1}),
\qquad
\operatorname{supp}(m_{\tau+1}) =
\mathcal{A}\cup\mathcal{R}_{\tau+1}.
\end{equation}
The capture system subsequently reads $\mathcal{R}_{\tau+1}$. When the interval between the two readouts is short enough relative to the frame period, and the scene changes little at the patch scale during this interval, we treat both readouts as observations of the same frame. 
Separately, to characterize the trade-off between accuracy and efficiency, we impose a target keep ratio $\rho \in (0,1]$ such that $\sum_{\tau=1}^{T/t} \|m_\tau\|_0 \approx \rho N$.
\subsection{FuturePS Module}\label{section_3_2}
\subsubsection{Feature Memory and  Visual Context}
Let $E_\tau^{(i)} \in \mathbb{R}^{d}$ denote the ViT patch embedding~\cite{dosovitskiy2020image} of the patch at location $i$ when it is acquired at step $\tau$.
For efficiency, token features are projected into a lower-dimensional space as \(z_\tau^{(i)} = W_p E_\tau^{(i)} + b_p,\ z_\tau^{(i)} \in \mathbb{R}^{d_p}\), where $i$ denotes the token index and $d_p$ is the projected dimension.
When scoring a non-anchor location $i$ at step $\tau$, FuturePS uses its most recently observed appearance, stored in $M_\tau^{(i)}$, together with change cues from the current anchor preview. If the location is selected, its newly acquired feature replaces the stored feature for the next step. Otherwise, the memory retains its previous value:
\begin{equation}
M_{\tau+1}^{(i)} =
\begin{cases}
z_\tau^{(i)}, & m_\tau^{(i)}=1,\\
M_\tau^{(i)}, & m_\tau^{(i)}=0.
\end{cases}
\end{equation}
The importance of a patch depends on both its local appearance and its role in the broader scene. We therefore concatenate the most recently observed feature at location $i$, $M_\tau^{(i)}$, with the spatial mean of the feature memory, $\bar z_\tau$, to form the
descriptor $h_\tau^{(i)}=[M_\tau^{(i)},\bar z_\tau]$ used for patch scoring.

\subsubsection{Anchor Preview and Motion Propagation}
As shown in Figure ~\ref{fig:method}, the preview in Eq.~\eqref{eq:two_stage_acquisition} uses a fixed set of $K$ anchor locations, $\mathcal{A}=\{a_k\}_{k=1}^{K}$, distributed approximately uniformly across the spatial patch grid.
We construct this layout by placing candidates at approximately equal intervals along both spatial axes and, when necessary, subsampling them to obtain $K$ locations.
We denote the observation at anchor $a_k$ by $x_{\tau,0}^{(a_k)}$, where the second subscript indicates the first frame within the tubelet.
Unlike conventional image resizing, this operation directly samples the sensor output at its native resolution, preserving fine-grained visual details within the sampled regions.
To estimate local motion cues at low computational cost, we simply compute the mean absolute pixel difference between corresponding anchor patches in consecutive tubelets:
\begin{equation}\label{eq:anchor_motion}
\delta_\tau^{(k)}
= \frac{1}{D_x}
\left\|x_{\tau,0}^{(a_k)}-x_{\tau-1,0}^{(a_k)}\right\|_1,
\end{equation}
where $D_x$ is the number of pixel-channel elements in a spatial patch, and $x_{\tau,0}^{(a_k)}$ contains the pixel values of anchor $a_k$ in the first frame of a tubelet. The differences are computed on the normalized image inputs used by the model. We retain the first tubelet in full and set $\delta_1^{(k)}=0$ for all anchors because no previous observation is available.
Then we propagate the anchor differences to other patch locations using Gaussian weights, based on the assumption that nearby locations often exhibit correlated visual changes:
\begin{equation}\label{eq:anchor_propagation}
w_{ik}
= \frac{\exp\!\left(-\|p_i-c_k\|_2^2/(2\sigma_m^2)\right)}
{\sum_{j=1}^{K}\exp\!\left(-\|p_i-c_j\|_2^2/(2\sigma_m^2)\right)}.
\end{equation}
Here, $p_i,c_k\in\mathbb{R}^2$ denote the coordinates of patch $i$ and anchor $k$ in patch-grid units. We set $\sigma_m=2$, corresponding to a spatial scale of two patches. The propagated cue, $c_\tau^{(i)}=\sum_{k=1}^{K}w_{ik}\delta_\tau^{(k)}$, supplies a spatial estimate of visual change at locations that have not yet been acquired at the current timestep. Together with historical features, it guides the selection of the remaining current-step patches.

\subsubsection{Motion--Staleness Feature Modulation}
The propagated visual-change cue describes the current preview, while staleness records how long each patch location has gone without an update. Let $\eta_\tau^{(i)}$ denote the number of consecutive unobserved timesteps immediately before selection at timestep $\tau$, and let the mask $m_\tau^{(i)}\in\{0,1\}$ indicate whether location $i$ is acquired at that timestep. We initialize $\eta_1^{(i)}=0$ and update it after acquisition as:
\begin{equation}\label{eq:staleness_update}
\eta_{\tau+1}^{(i)}
=\left(1-m_\tau^{(i)}\right)\left(\eta_\tau^{(i)}+1\right).
\end{equation}
Thus, observed locations are reset to zero, whereas unobserved locations accumulate staleness. This state allows the scoring network to account for differences in the age of the cached observations.
As shown in Figure~\ref{fig:method}, we condition a channel-wise gate on staleness and propagated visual change, and modulate the global-local concatenated feature $h_\tau^{(i)}\in\mathbb{R}^{2d_p}$:
\begin{equation}\label{eq:motion_staleness_gate}
\begin{aligned}
g_\tau^{(i)}
&=\operatorname{sigmoid}\!\left(W_g[\eta_\tau^{(i)},c_\tau^{(i)}]+b_g\right),\\
\tilde h_\tau^{(i)}
&=h_\tau^{(i)}\odot\left(1+g_\tau^{(i)}\right),
\end{aligned}
\end{equation}
where $[\cdot,\cdot]$ denotes concatenation, $\odot$ is element-wise multiplication. The modulated feature is then used to produce the importance score of each patch. 

\subsubsection{Patch Scoring and Timestep-aware Training}
Given the modulated memory-context feature $\tilde h_\tau^{(i)}$, a lightweight MLP predicts the importance score of each patch. The scorer consists of $L$ blocks of Linear $\rightarrow$ LayerNorm~\cite{ba2016layer} $\rightarrow$ GELU~\cite{hendrycks2016gaussian}, followed by a linear layer that outputs a scalar score. During training, the scores are converted into a softmax distribution for multinomial sampling without replacement, encouraging exploration over candidate patches. At inference time, deterministic top-$k$ selection is used instead to make the sampling decisions consistent and reproducible. 
% fig
\begin{figure*}[t!]
  \includegraphics[width=\textwidth]{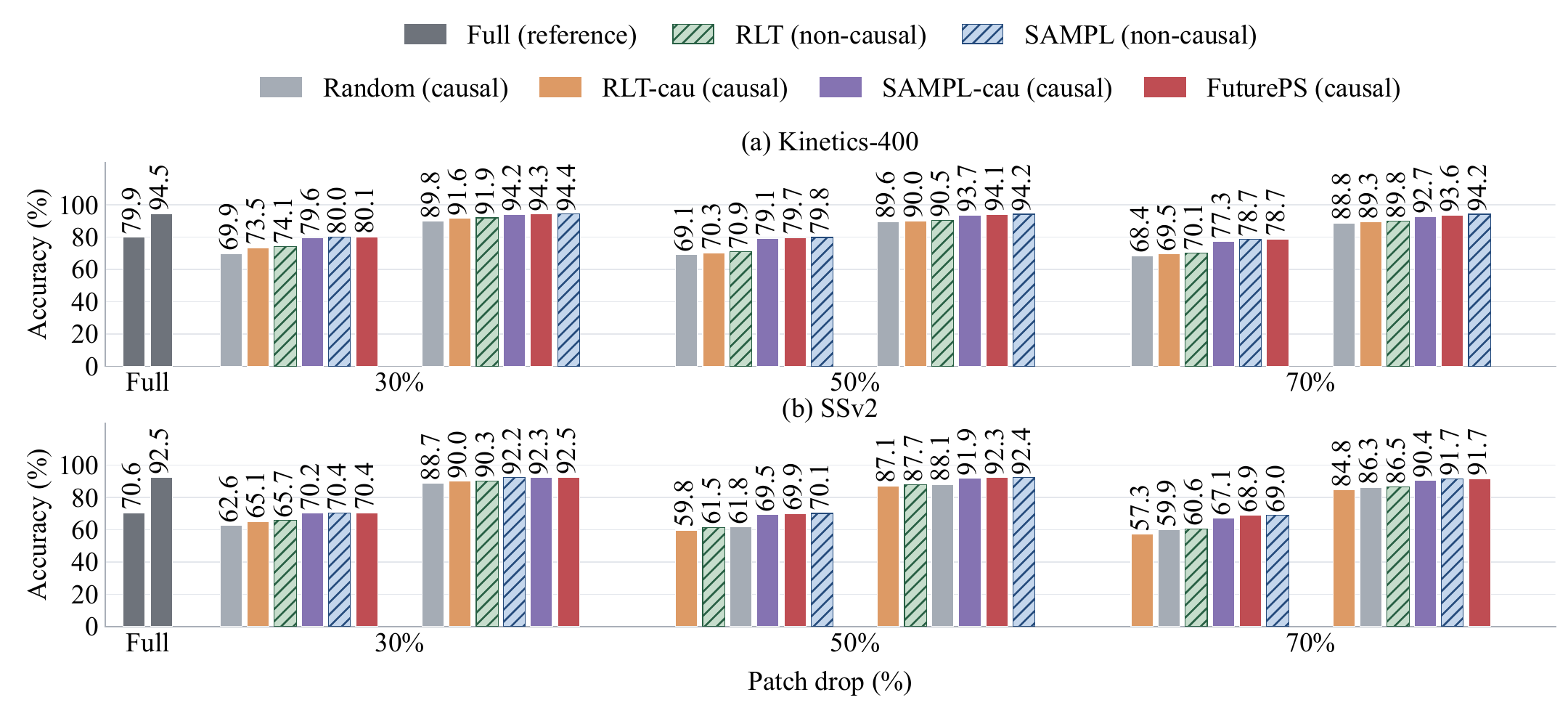}
  \caption{Results on \textbf{(a)} Kinetics-400 and \textbf{(b)} SSv2. At each drop ratio, the left/right groups show Top-1/Top-5 accuracy, sorted in ascending order. Full denotes the full-token ViT-B baseline. Grouped bars compare methods at 30\%, 50\%, and 70\% drop ratios.
Hatched bars indicate non-causal methods, and colored solid bars indicate methods supporting causal acquisition.}
  \label{fig:videoaction}
\end{figure*}
To provide a fine-grained semantic training signal for the lightweight scorer, we use attention-derived patch importance~\cite{hu2025sampl} as supervision. 
Let $A^{(\ell,h)}$ and $V^{(\ell,h)}$ denote the attention matrix and value vectors at layer $\ell$ and head $h$, respectively, and let $N$ be the number of patch tokens in the full clip. For a vision encoder with global average pooling, the importance reward of patch $j$ is obtained by aggregating its incoming attention over query tokens and weighting it by the corresponding value-vector norm:
\begin{equation}\label{eq:attn_reward}
r_j=\sum_{\ell\in\mathcal{L}}\sum_{h=1}^{H}
\left(\frac{1}{N}\sum_{u=1}^{N}A_{u,j}^{(\ell,h)}\right)
\left\|V_j^{(\ell,h)}\right\|_2.
\end{equation}
Here, $\mathcal{L}$ denotes the set of supervision layers, and $H$ is the number of attention heads. For encoders equipped with a class token, the incoming-attention average can instead be replaced by $A_{\mathrm{cls},j}^{(\ell,h)}$. Only the rewards associated with retained patches are used for supervision.
Let $\mathcal{S}_\tau$ denote the indices of retained patches at timestep $\tau$, with $s_j$ and $r_j$ representing their sampler scores and rewards, respectively. To reduce variations in supervision across timesteps, we normalize the scores and rewards independently within each timestep:
\begin{equation}\label{eq:step_norm_new}
\begin{aligned}
p_{\tau,j}
&=
\frac{\exp(s_j/T_{\mathrm{loss}})}
{\sum_{m\in\mathcal{S}_\tau}\exp(s_m/T_{\mathrm{loss}})}, \\
q_{\tau,j}
&=
\frac{r_j}
{\sum_{m\in\mathcal{S}_\tau}r_m+\epsilon},
\qquad j\in\mathcal{S}_\tau.
\end{aligned}
\end{equation}
Here, $p_{\tau,j}$ denotes the sampler-predicted importance distribution over retained patches, and $q_{\tau,j}$ denotes the corresponding numerically stabilized normalized reward. We set $T_{\mathrm{loss}}=2.0$ to control the softness of the predicted distribution, while using a temperature of $1.0$ for patch sampling. Additionally, $\epsilon=10^{-8}$ ensures numerical stability. Then the timestep-aware sampler loss is defined as:
\begin{equation}\label{eq:loss_step_new}
\mathcal{L}_{\mathrm{PS}}
=-\frac{1}{|\mathcal{T}_{\mathrm{valid}}|}
\sum_{\tau\in\mathcal{T}_{\mathrm{valid}}}
\sum_{j\in\mathcal{S}_\tau}
\operatorname{sg}(q_{\tau,j})\log p_{\tau,j},
\end{equation}
where $\mathcal{T}_{\mathrm{valid}}=\{\tau:|\mathcal{S}_\tau|>0\}$ and $\operatorname{sg}$ denotes stop-gradient, preventing the model from modifying the reward targets to minimize the loss. 
The objective normalizes scores and rewards within each timestep and averages the resulting losses over valid timesteps, avoiding cross-timestep competition and reducing sensitivity to differences in reward magnitude across time. This encourages the sampler to learn relative patch importance within each timestep and helps stabilize training. The overall training objective is
$\mathcal{L}=\mathcal{L}_{\mathrm{task}}+\lambda\mathcal{L}_{\mathrm{PS}}$, where $\mathcal{L}_{\mathrm{task}}$ denotes the classification loss
$\mathcal{L}_{\mathrm{cls}}$ for video action recognition task or the
supervised fine-tuning loss $\mathcal{L}_{\mathrm{SFT}}$ for video
question answering task, with $\lambda=1$ in our settings.

% Experiment
\section{Experiments}
% fig
\begin{figure*}[t!]
  \includegraphics[width=\textwidth]{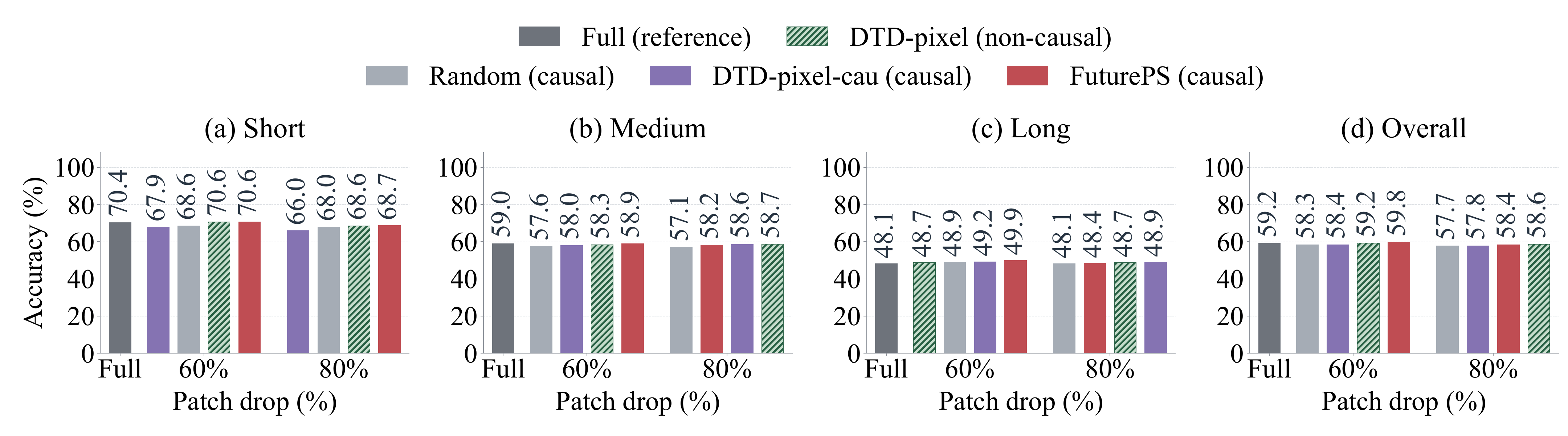}
  \caption{\textbf{Results on VideoMME.}
Accuracy on \textbf{(a)} short, \textbf{(b)} medium, and \textbf{(c)} long videos, together with \textbf{(d)} overall accuracy, at 60\% and 80\% patch drop ratios.
Full denotes the full-token Qwen2.5-VL-3B baseline.
Hatched bars indicate non-causal DTD-pixel, and colored solid bars indicate causal methods.
}
  \label{fig:videomme}
\end{figure*}
\begin{figure*}[t!]
  \includegraphics[width=\textwidth]{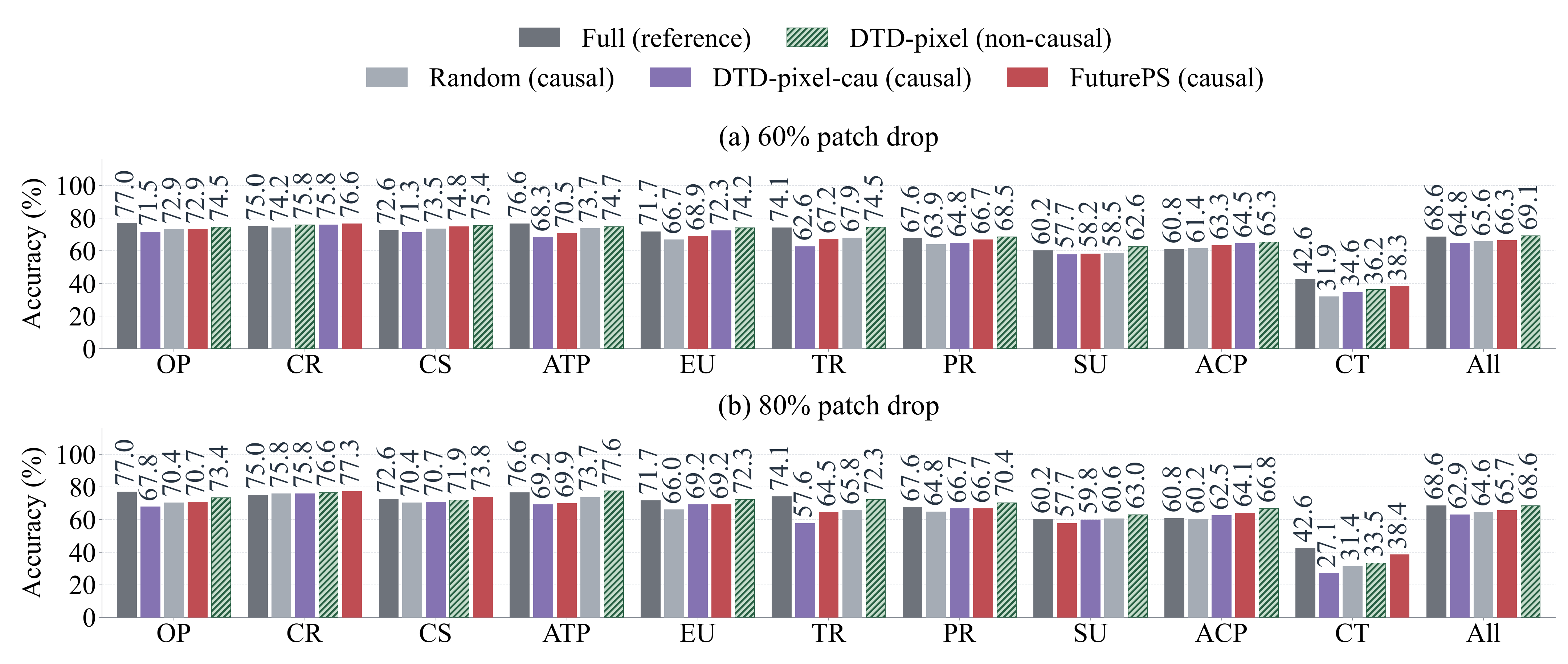}
  \caption{\textbf{Performance on real-time visual understanding subset of StreamingBench.}
Results at \textbf{(a)} 60\% and \textbf{(b)} 80\% patch drop.
Full denotes the full-token Qwen2.5-VL-3B baseline.
Hatched bars indicate non-causal DTD-pixel, and colored solid bars indicate Random, DTD-pixel-cau, and FuturePS, which support causal acquisition.
Tasks comprise Object Perception (OP), Causal Reasoning (CR), Clips Summarization (CS), Attribute Perception (ATP), Event Understanding (EU), Text-Rich Understanding (TR), Prospective Reasoning (PR), Spatial Understanding (SU), Action Perception (ACP), and Counting (CT).}
  \label{fig:streamingbench}
\end{figure*}
\subsection{Experimental Setup}
\paragraph{Video Action Recognition Task}
We initialize ViT-B from VideoMAE checkpoints~\cite{tong2022videomae} fine-tuned on Kinetics-400~\cite{kay2017kinetics} or SSv2~\cite{goyal2017something}. We jointly train the encoder and FuturePS ($d_p=256$, $K=36$, four-layer MLP of width 384) with AdamW ($\beta_1=0.9$, $\beta_2=0.999$, weight decay 0.05). The sampler base learning rate is $10^{-5}$, scaled linearly with batch size, and the encoder uses one tenth of this rate. The effective batch size is 384. We train for up to 15 epochs on SSv2 and 10 on Kinetics-400, using attention from layers 9--12 for supervision and disabling CutMix, MixUp, and random erasing. Each clip contains 16 frames at $224\times224$, with the first two-frame tubelet retained in full. Inference uses five clips and three crops on Kinetics-400 and two clips and three crops on SSv2. Each clip--crop pair is one view. We average the main FuturePS results over three seeds and use seed 0 for ablations.
All experiments are conducted on RTX 4090 GPUs with Ubuntu 22.04, CUDA 11.6, and PyTorch 1.12.1.
\paragraph{Video Question Answering Task}
We fine-tune Qwen2.5-VL-3B~\cite{bai2025qwen25vl} with FuturePS on 100K samples from LLaVA-Video-178K~\cite{zhang2410video} and 3K from VideoChat-Flash~\cite{li2024videochat}. FuturePS uses $d_p=640$, an MLP width of 512, and 36 or 25 anchors at 60\% or 80\% drop, respectively, with equal budgets across timesteps. We freeze the vision encoder, supervise the sampler with attention from its full-attention layers (7, 15, 23, and 31), and fine-tune the projector and language model using LoRA ($r=8$, $\alpha=16$) for one epoch at a learning rate of $10^{-5}$ and batch size 32. Videos are sampled at 1 FPS and up to $448\times448$ pixels, with at most 64 frames during training and 900 at inference. Results are averaged over three seeds.
All experiments are conducted on RTX PRO 6000 GPUs with Ubuntu 22.04, CUDA 12.8, and PyTorch 2.8.0. 
%%%
\subsection{Experimental Results}
\begin{figure}[t!]
  \includegraphics[width=0.49\textwidth]{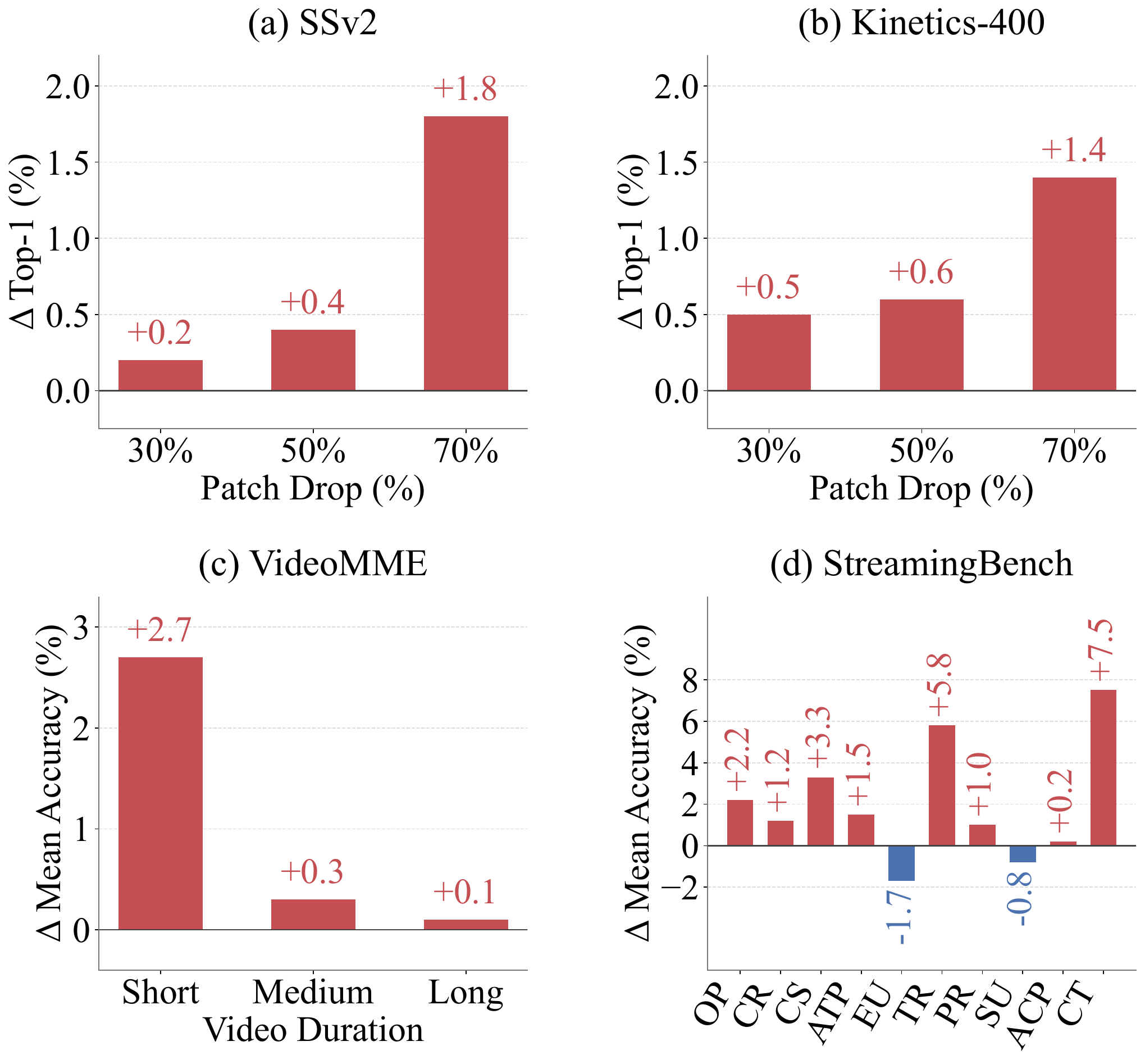}
  \caption{Accuracy differences between FuturePS and causal baselines.
\textbf{Top:} Top-1 differences relative to SAMPL-cau on SSv2 and Kinetics-400 under different patch-drop ratios.
\textbf{Bottom:} Accuracy differences relative to DTD-pixel-cau across VideoMME duration subsets and StreamingBench tasks, equally averaged over 60\% and 80\% drop ratios.
Red and blue indicate accuracy improvements and decreases, respectively.}
  \label{fig:action_vqq_curve}
\end{figure}

\paragraph{Results on Video Action Recognition Task}
Figure~\ref{fig:videoaction} evaluates FuturePS on Kinetics-400 and SSv2 at patch drop ratios of 30\%, 50\%, and 70\%. Beyond recognition accuracy, the comparison also separates methods that select tokens after observing the full clip from those that must make selection decisions under causal video acquisition constraints, as indicated by non-causal or causal methods. 
Across this range, FuturePS consistently achieves higher Top-1 accuracy than the pixel-change baseline RLT~\cite{choudhury2024don} and remains competitive with learnable baseline SAMPL~\cite{hu2025sampl}, which scores patches after observing the full clip. Even at 70\% drop, FuturePS reaches 78.7\% Top-1 accuracy on Kinetics-400 and 68.9\% on SSv2. These results are within 1.2 and 1.7 percentage points of the corresponding full-token baselines, respectively.
\paragraph{Results on Video Question Answering Task}
On VideoMME~\cite{fu2025video}, FuturePS achieves 59.8\% and 58.4\% overall accuracy at 60\% and 80\% patch drop, respectively, outperforming the other causal methods at both budgets (Fig.~\ref{fig:videomme}). At 60\% drop, it also exceeds post-capture DTD-pixel~\cite{yao2025timechat} on medium and long videos by 0.6 and 1.2 percentage points, respectively. Table~\ref{tab:vqa_baselines} extends the comparison to two methods which prune tokens after the vision encoder, VidCom$^2$~\cite{liu2025video} and VisionZip~\cite{yang2025visionzip}. Despite operating under causal acquisition constraints, FuturePS achieves competitive results compared with both.
On StreamingBench~\cite{lin2024streamingbench}, FuturePS reaches 66.3\% and 65.7\% overall accuracy at the same two budgets (Fig.~\ref{fig:streamingbench}). Counting illustrates a task-specific advantage that persists as fewer patches are retained: the lead over DTD-pixel increases from 2.1 points at 60\% drop to 4.9 points at 80\% drop.
\paragraph{Performance Under Causal Acquisition Constraints}
Figure~\ref{fig:action_vqq_curve} summarizes the accuracy differences between FuturePS and the causal baselines. For action recognition, FuturePS achieves higher Top-1 accuracy than SAMPL-cau, the causal variant of SAMPL, at every tested drop ratio on both datasets. As the patch drop increases from 30\% to 70\%, the gap widens from 0.5 to 1.4 percentage points on Kinetics-400 and from 0.2 to 1.8 points on SSv2. Thus, on both datasets, the advantage of FuturePS is greatest when the acquisition budget is tightest.
For VideoQA, the gains over DTD-pixel-cau vary with video duration and task. Averaged over 60\% and 80\% drop, FuturePS gains 2.7 points on short VideoMME videos, with smaller gains on medium and long videos (0.3 and 0.1 points, respectively). On StreamingBench, FuturePS improves accuracy on eight of ten tasks. The largest gains occur in counting (+7.5 points) and text-rich understanding (+5.8 points), while event understanding and spatial understanding show modest declines. These results identify where causal patch selection makes the greatest difference in our evaluation: at tight acquisition budgets for action recognition and on counting and text-rich tasks for streaming VideoQA.
% table
\begin{table}[h!]
  \caption{Comparison with token compression methods on VideoMME.}
  \label{tab:vqa_baselines}
  \resizebox{0.48\textwidth}{!}{%
  \begin{tabular}{lccccc}
    \toprule
    Method & Drop Ratio & Short $\uparrow$ & Medium $\uparrow$ & Long $\uparrow$ & Avg. $\uparrow$ \\
    \midrule
    VisionZip \cite{yang2025visionzip} & 80\% & 65.6 & 59.0 & 50.8 & 58.4 \\
   VidCom$^2$ \cite{liu2025video} & 80\% & 68.3 & 60.1 & 52.1 & 60.2 \\
    FuturePS & 80\% & 68.7 & 58.2 & 48.4 & 58.4 \\
    \bottomrule
  \end{tabular}
  }
\end{table}
\subsection{Ablation Studies}
\paragraph{Analysis of anchor strategies}
As shown in Table~\ref{tab:ablation_combined}, removing anchors (FuturePS-no-anchor) drops Top-1 accuracy from 70.1 to 68.9, confirming that anchor patches provide essential temporal priors for stable token selection. Reducing the anchor count (anchor-25, 69.6) only partially recovers performance, indicating that a moderate number of anchors is critical. We further compare anchor allocation strategies on Kinetics-400 and SSv2. Motion-adaptive allocation yields a marginal gain on SSv2 (+0.1) but no benefit on K400, consistent with the intuition that motion cues matter more for temporally-heavy datasets. However, shifting anchors every timestep (Motion-StepShift) provides no benefit. We think that the frequent anchor shifts may cause FuturePS to focus too much on local motion, thereby reducing its grasp of global semantics. Thus, it turns out that fixed uniform anchors serve as a robust, task-agnostic compromise that preserves architectural simplicity while maintaining competitive performance.
\paragraph{Analysis of FuturePS components}
Table~\ref{tab:futureps_components} examines the roles of patch scorer, feature modulation, and regular refresh in FuturePS.
At 70\% patch drop ratio, removing the motion gate module reduces Top-1 accuracy
from 68.9\% to 68.1\%, supporting the use of patch staleness and
anchor-derived changes to modulate historical features.
Fixed anchors with random complementary selection achieve 67.9\%,
compared with 68.9\% for FuturePS, further demonstrating the benefit
of a learnable MLP scorer beyond the anchor set.

To examine whether historical importance alone provides sufficient
guidance, cached-score selection updates scores at observed locations
while reusing previous scores elsewhere, without forced anchors or
motion gate modulation. This alternative achieves 67.8\%
Top-1 accuracy, 1.1 percentage points below FuturePS. The comparison
supports the combined observation-refresh and feature-modulation
design that historical scores alone may not reflect the importance of
regions as their visual content changes.
% table
\begin{table}[t]
\centering
\caption{Ablation study of anchor strategies.}
\label{tab:ablation_combined}
\footnotesize
\setlength{\tabcolsep}{3pt}
\renewcommand{\arraystretch}{1.1}

\begin{tabular}{@{}lccccc@{}}
\toprule
\multirow{2}{*}{Anchor Setting}
& \multirow{2}{*}{\shortstack{Patch Drop (\%)}}
& \multicolumn{2}{c}{SSv2 (\%)}
& \multicolumn{2}{c}{K400 (\%)} \\
\cmidrule(lr){3-4}
\cmidrule(lr){5-6}
& & Top-1 & Top-5 & Top-1 & Top-5 \\
\midrule
% \rowcolor{gray!20}
\textbf{FuturePS (default)}
& 50 & 70.1 & 92.3 & 79.7 & 94.1 \\
FuturePS-no-anchor
& 50 & 68.9 & 91.6 & 78.9 & 93.9 \\
FuturePS-anchor-25
& 50 & 69.6 & 91.9 & 79.6 & 94.1 \\
\midrule
\textbf{Fixed Anchor}
& 50 & 70.1 & 92.3 & 79.7 & 94.1 \\
Motion-guided Anchor
& 50 & 70.2 & 92.3 & 79.7 & 94.0 \\
Motion-StepShift Anchor
& 50 & 69.9 & 92.2 & 79.7 & 94.1 \\
\bottomrule
\end{tabular}
\end{table}

\begin{table}[t]
\centering
\caption{Component ablations on SSv2.}
\label{tab:futureps_components}
\footnotesize
\setlength{\tabcolsep}{3pt}
\renewcommand{\arraystretch}{1.1}

\begin{tabular}{@{}lccc@{}}
\toprule
\multirow{2}{*}{Method}
& \multirow{2}{*}{\shortstack{Patch Drop (\%)}}
& \multicolumn{2}{c}{SSv2 (\%)} \\
\cmidrule(lr){3-4}
& & Top-1 & Top-5 \\
\midrule
% \rowcolor{gray!20}
\textbf{FuturePS (default)}
& 70 & \textbf{68.9} & \textbf{91.6} \\
FuturePS w/o motion gate
& 70 & 68.1 & 91.2 \\
Fixed anchors + random selection
& 70 & 67.9 & 91.1 \\
Cached-score selection
& 70 & 67.8 & 90.9 \\
\bottomrule
\end{tabular}
\end{table}

%
% fig
\begin{figure*}[t]
  \includegraphics[width=\linewidth]{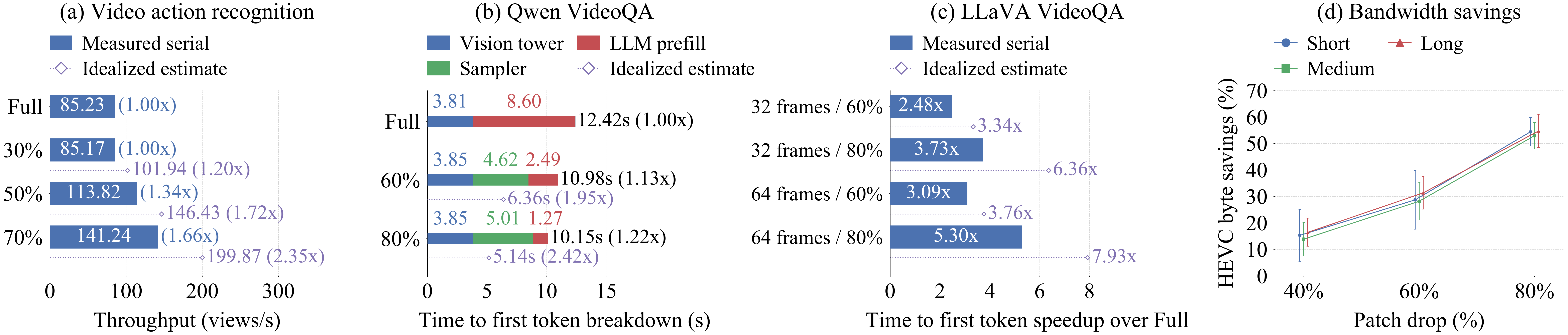}
  \caption{\textbf{Efficiency across video tasks.} \textbf{(a)} Video action recognition throughput on SSv2. \textbf{(b)} Qwen2.5-VL Time-To-First-Token (TTFT) breakdown on VideoMME sampled at 1 FPS. \textbf{(c)} LLaVA-OneVision TTFT speedups with 32 or 64 uniformly sampled frames. Bars show serial measured performance, while diamonds denote idealized estimates with sampling overhead hidden. \textbf{(d)} Bandwidth savings estimated from paired HEVC file sizes, where error bars indicate across-video standard deviations.}
  \label{fig:efficiency_overview}
\end{figure*}
\subsection{System-Level Efficiency Analysis}
Figure~\ref{fig:efficiency_overview} summarizes inference efficiency and bandwidth savings across the video action recognition task and VideoQA task. Our default implementation runs patch sampling and downstream model inference sequentially. The FuturePS sampler first processes the video, and the sparse videos are then fed to the model. The measured serial performance therefore includes sampling overhead. In the intended edge deployment, patch sampling operates during video capture, providing sparse observations directly to the downstream model. We approximate this setting by excluding the measured sampling overhead from the inference path as idealized estimates. 

\textbf{Video action recognition task.}
On 3,000 SSv2 videos evaluated on an RTX 4090 (batch size 8), 70\% patch drop raises throughput from 85.2 to 141.2 views/s, yielding a measured speedup of $1.66\times$ ($2.35\times$ idealized). Total computation falls from 180.5 to 47.2 GFLOPs per view, and peak allocated GPU memory decreases by 53.5\%. The FuturePS sampler alone requires 1.32 GFLOPs per view, compared with 10.14 GFLOPs for SAMPL-cau.

\textbf{VideoQA task.}
At 80\% drop, Qwen2.5-VL-3B reduces language-model prefill time from 8.60 to 1.27\,s on an A800 GPU (batch size 1), but sampling overhead and unchanged vision-tower time limit the measured time-to-first-token speedup to $1.22\times$. LLaVA-OneVision-1.5-4B~\cite{an2025llava} processes sparse inputs before visual encoding, so both the vision tower and language model benefit. Its measured speedup reaches $3.73\times$ with 32 frames and $5.30\times$ with 64 frames at the same nominal drop ratio.

\textbf{Bandwidth savings.}
Figure~\ref{fig:efficiency_overview} (d) reports bandwidth savings estimated from encoded video bytes. We use 100 videos of short, medium, and long duration, respectively, from VideoMME, paired across 40\%, 60\% and 80\% drop ratios. Full and masked videos use the same frames, sampled at 1 FPS with identical spatial resolution and frame rate, and are re-encoded without audio using HEVC~\cite{sullivan2012overview} (libx265, medium preset, CRF 23, YUV420p). Mean per-video savings increase consistently across duration groups, reaching \(28.18\%\) to \(31.33\%\) at a 60\% patch drop and \(52.94\%\) to \(54.75\%\) at 80\%. Error bars represent variation across videos, as the encoded byte count depends on video content. These substantial reductions in encoded data demonstrate the potential of sparse acquisition to alleviate bandwidth demands, particularly in bandwidth-constrained transmission scenarios.
\subsection{Visualizations and Case Analysis}
% fig
\begin{figure}[t!]
  \includegraphics[width=0.48\textwidth]{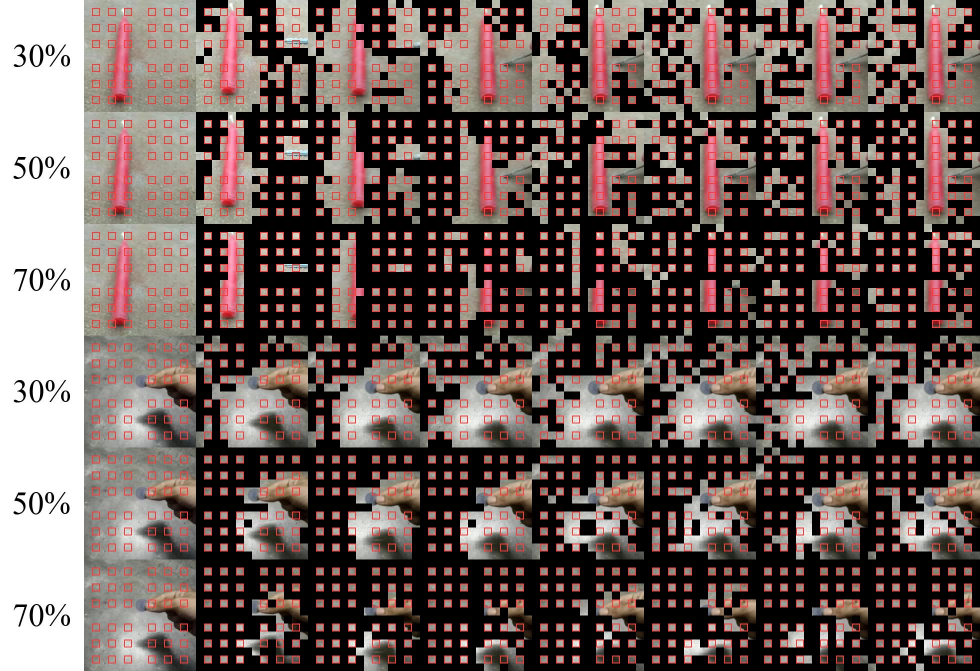}
  \caption{More examples on the video action recognition task. Anchor patches (red boxes) are uniformly distributed within each frame to provide coarse global context. We show examples with drop ratios of 70\%, 50\%, and 30\%. As sparsity increases, the sampled patches become progressively sparser, while FuturePS consistently focuses on informative regions, demonstrating robustness to patch allocation for target sparsity.}
  \label{fig:sparse_visualization}
\end{figure}
\begin{figure*}[t!]
  \includegraphics[width=\textwidth]{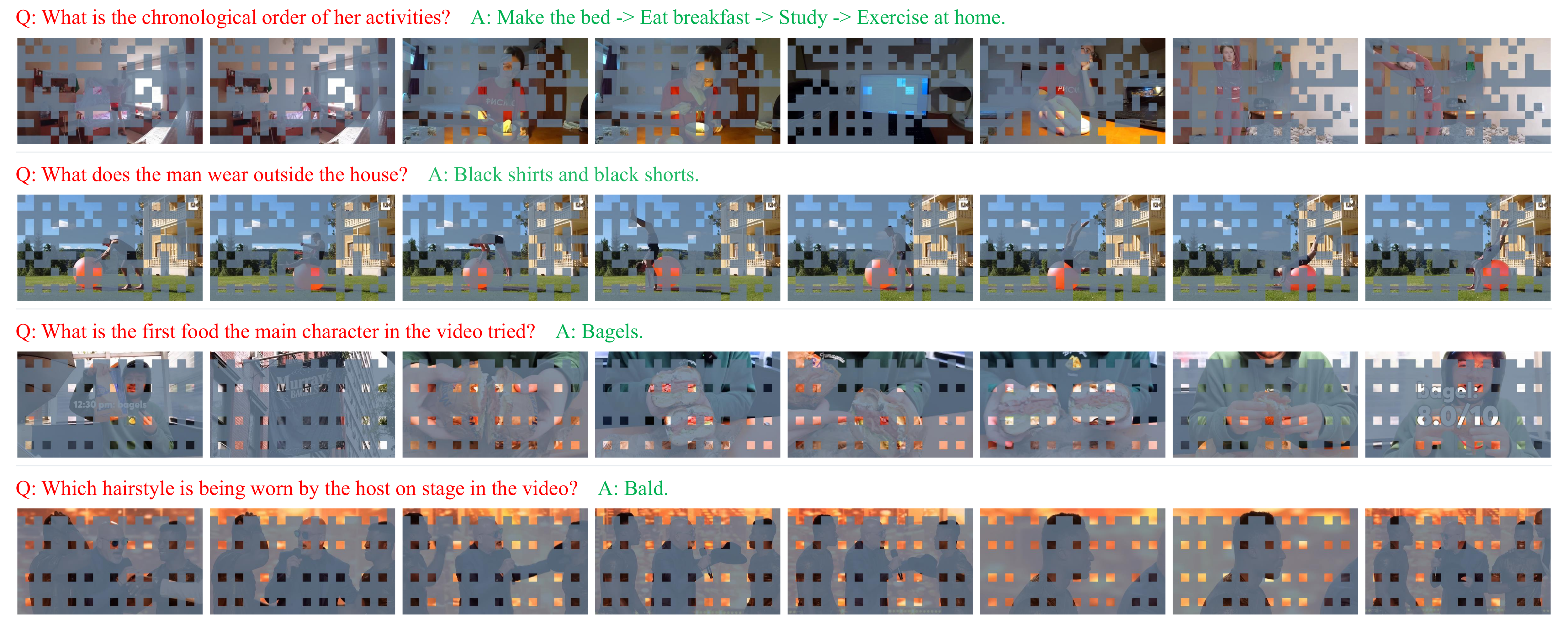}
  \caption{Qualitative examples of FuturePS on VideoMME at target patch drop ratios of 60\% (top two rows) and 80\% (bottom two rows). Each row presents a question, the correctly predicted answer, and eight selected frames from the corresponding video. Unshaded regions indicate retained patches.}
  \label{fig:sparse_visualization_vqa}
\end{figure*}

As shown in Figure \ref{fig:sparse_visualization}, we provide additional qualitative examples to illustrate the behavior of FuturePS on the video action recognition task. In each example, we overlay red rectangular boxes on the selected anchor patches to highlight their spatial locations. These anchors are uniformly distributed across frames, providing coarse global coverage while remaining sensitive to semantic changes. Specifically, we show two representative videos, each at target drop ratios of 30\%, 50\%, and 70\%. As the drop ratio increases, the spatial sampling becomes progressively sparser. Nevertheless, FuturePS consistently prioritizes informative regions across all settings. Besides, we also visualize the effect of FuturePS on the VideoQA task. We sample 8 key frames per row for each question as shown in Figure \ref{fig:sparse_visualization_vqa}. The top two rows use a 60\% drop ratio, and the bottom two rows use an 80\% drop ratio. Under both drop ratios, FuturePS successfully preserves patches that correspond to semantically critical regions, such as human actions and object interactions, while discarding redundant background areas. Notably, even at an aggressive drop ratio of 80\%, the model maintains a consistent ability to focus on informative content across time. These results demonstrate that FuturePS adaptively allocates the token budget to salient spatiotemporal regions.
% fig
\begin{figure*}[!t]
  \centering
  \includegraphics[width=\textwidth]{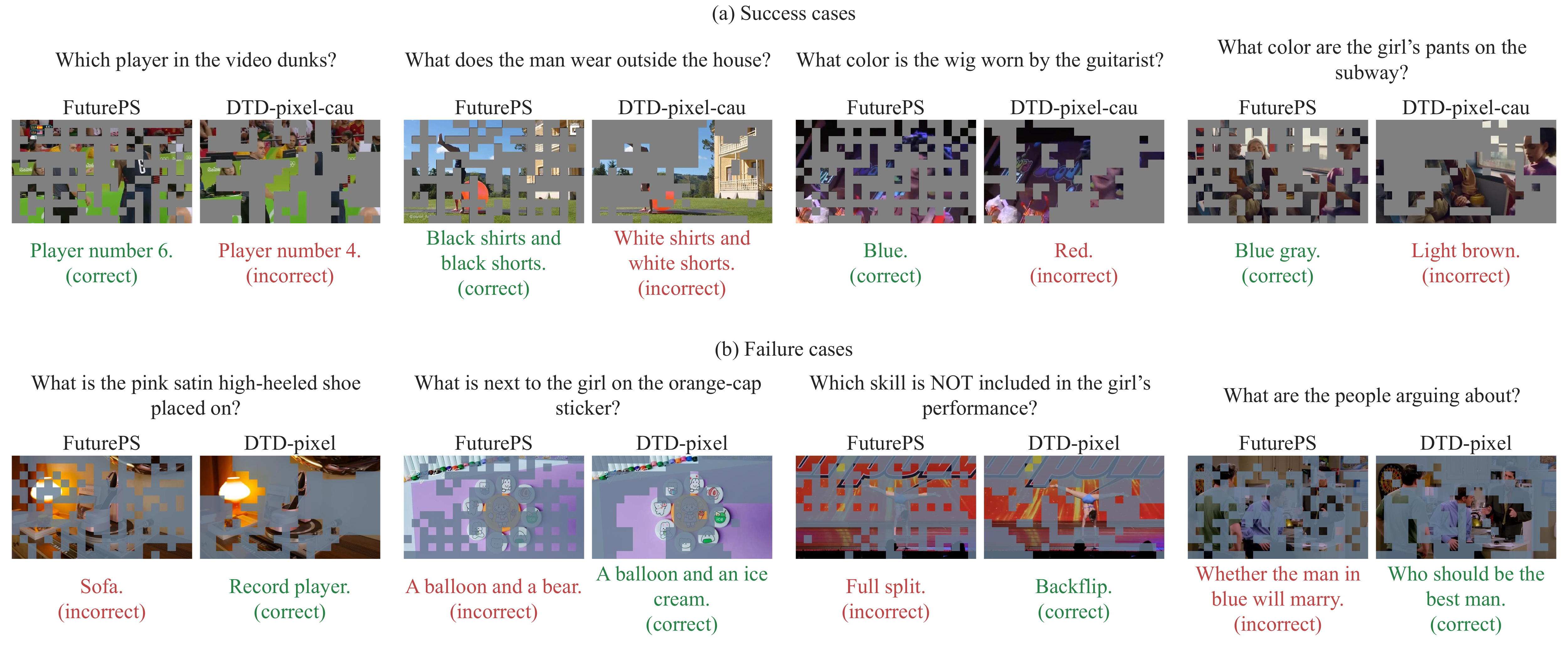}
  \caption{Comparison of FuturePS (left) with \textbf{(a)} DTD-pixel-cau and \textbf{(b)} DTD-pixel (right) on success and failure cases on VideoMME at 60\% drop ratio.}
  \label{fig:success_case_fail}
\end{figure*}

In the FuturePS module, motion cues serve as a modulation rather than the sole decision factor. FuturePS is trained to align with the vision encoder's attention map distribution, which favors retaining patches with higher attention scores, as they typically correspond to more salient visual content~\cite{yang2025visionzip}. To illustrate this, we further select some cases to clarify that FuturePS manages to keep regions aligned with linguistic concepts. As shown in Figure \ref{fig:success_case_fail} (a), the left mask is from FuturePS and the right mask is from DTD-pixel-cau. Despite appearing more fragmented, FuturePS retains more important visual information and achieves better global coverage at the same retained ratio. Meanwhile, the failure cases in Figure~\ref{fig:success_case_fail} (b) highlight the limitation of question-agnostic patch selection. Although FuturePS provides broad spatial coverage, it does not explicitly prioritize question-relevant evidence, so fine-grained details and spatiotemporal relations may be insufficiently preserved. This motivates combining causal acquisition with question-aware processing. For example, if a question associated with a video is known in advance, it can be provided before video capture so that the sampler may retain question-relevant patches more selectively. However, such prompt-guided acquisition may discard visual information needed for other questions or downstream tasks, limiting the reusability of the captured content. Therefore, FuturePS adopts prompt-independent sampling to preserve broadly useful visual information.
\subsection{Active Capturing Demonstration}
% fig
\begin{figure*}[t!]
\centering
  \includegraphics[width=\textwidth]{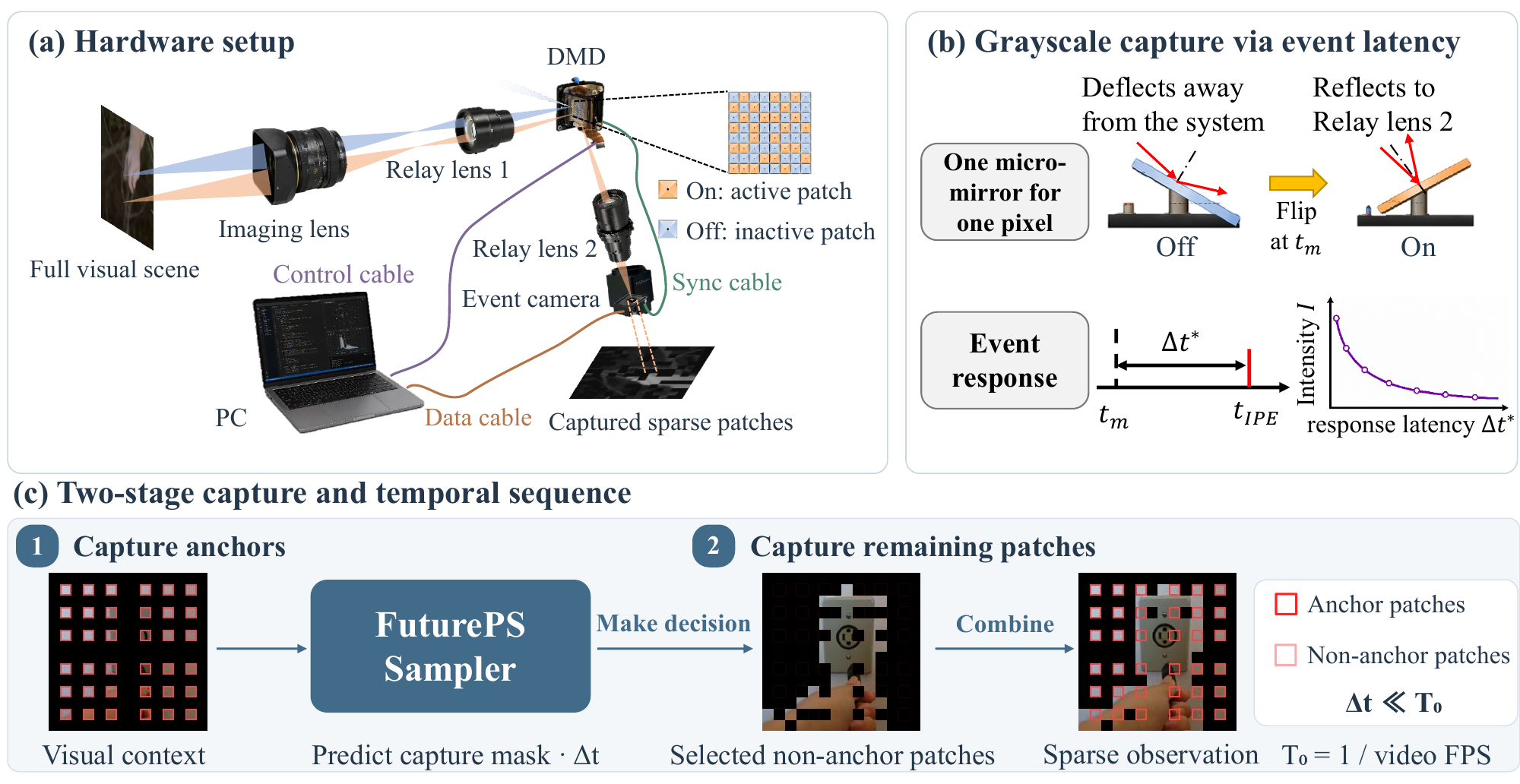}
  \caption{
    \textbf{Detailed schematic of the AsynTemMap acquisition system.} (a) The real-world scene is imaged onto the DMD surface, where activated (On) micromirrors reflect light toward the event camera to capture grayscale information from sparse patches.
    (b) For an individual pixel, flipping its corresponding micromirror triggers an initial positive event (IPE) after a latency $\Delta t^*$. This latency is inversely proportional to the pixel intensity $I$, enabling grayscale capture via event latency.
    (c) Based on the visual context from anchor patches, the FuturePS Sampler determines which non-anchor patches to capture and sends corresponding commands to the hardware acquisition system. The DMD then switches the selected micromirrors to acquire these patches, which are combined with the anchor patches to form a sparse observation. The $\Delta t$ latency of mask prediction is much shorter than the frame interval $T_0 = 1/\mathrm{FPS}$.
    }
  \label{fig:asyntemmap}
\end{figure*}
%

% \paragraph{AsynTemMap Acquisition System}
The FuturePS framework is implemented on the \textbf{Asynchronous Temporal Mapping (AsynTemMap)} hardware~\cite{baoAsynchronousTemporalMapping2026}, which provides a programmable sensing front-end for spatiotemporally sparse grayscale acquisition.
Unlike conventional cameras that acquire dense frames, AsynTemMap enables selective visual acquisition at the sensor level by integrating a Digital Micromirror Device (DMD) with an event camera.
The hardware configuration and its underlying intensity-encoding mechanism are illustrated in Fig.~\ref{fig:asyntemmap} (a) and (b), respectively.

\textbf{Optical and Electrical Architecture.}
As shown in Fig.~\ref{fig:asyntemmap}(a), the imaging lens projects the real-world scene onto an intermediate image plane, which is subsequently re-imaged onto the DMD surface by relay lens 1.
Each DMD micromirror can be independently switched between two states to control the optical path.
In the ON state, incident light is directed through relay lens 2 and imaged onto the event camera sensor, whereas in the OFF state, light is deflected away from the imaging path.
By selectively activating the micromirrors, the system optically gates the corresponding regions of the scene, enabling sparse patch acquisition.
The DMD and event camera are temporally synchronized through a sync cable, allowing the micromirror switching times to be associated with the generated events.
Meanwhile, the control cable delivers sampling commands from the processing host to the DMD, and the data cable transfers the event stream from the event camera to the host for grayscale recovery.

\textbf{Event-Latency-Based Intensity Encoding.}
Fig.~\ref{fig:asyntemmap} (b) illustrates the grayscale acquisition mechanism for an individual pixel.
When its corresponding DMD micromirror switches from OFF to ON at time $t_m$, the incident light induces a positive brightness transition at the event camera pixel.
This transition triggers an initial positive event (IPE) at time $t_{\mathrm{IPE}}$.
The response latency is defined as $\Delta t^* = t_{\mathrm{IPE}} - t_m$, which encodes the incident light intensity $I(x,y)$ according to the temporal-mapping principle \(I(x,y) \propto \frac{1}{\int_0^{\Delta t^*} TR(t)\,\mathrm{d}t}\).
Here, $TR(t)$ denotes the time-varying optical transmittance following the micromirror switching onset.
Since the DMD switching is sufficiently fast, $TR(t)$ can be approximated as a step function, yielding $I(x,y) \propto 1/\Delta t^*$.
Consequently, brighter pixels produce shorter IPE latencies, whereas darker pixels exhibit longer response latencies.

\textbf{Sparse Grayscale Readout.}
To recover grayscale information, the system first identifies the IPEs generated by the activated regions and computes their latencies relative to the corresponding micromirror switching times.
These latencies are then converted into grayscale intensities using a pre-calibrated lookup table based on the temporal-mapping principle.
As only the selected DMD regions are activated, grayscale values are acquired exclusively from the requested patches, avoiding the need to capture a complete dense frame.
This programmable acquisition mechanism allows FuturePS to directly control which visual information is sensed and delivered for downstream perception.

\textbf{AsynTemMap Capturing Strategy.}
To enable online and adaptive visual token acquisition, FuturePS adopts a two-stage capturing strategy. As shown in Figure \ref{fig:asyntemmap} (c), at each timestep, a sparse set of anchor patches is first acquired to provide a coarse yet global view of the current frame. Conditioned on this partial observation, the FuturePS module predicts a binary capturing mask that determines which additional patches should be acquired. The final set of tokens is then formed by combining the anchor patches with the rest of the selected patches indicated by the predicted mask. This design introduces a slight temporal offset between the acquisition of anchor and non-anchor patches. However, the latency is negligible in practice, as the inference time of FuturePS is on the order of a few milliseconds, which is substantially shorter than the frame interval in typical video streams. 
We further measure the mask decision latency $\Delta t$ on an Intel Core i7-1165 G7 CPU using 8 threads and a batch size of 1. Across the three patch-drop settings, $\Delta t$ averages 3.58 ms, well below the frame interval (133 ms) at 7.5 fps.

\section{Conclusion}
We propose \textbf{FuturePS}, a novel patch sampler designed to tackle the challenges of causal patch sampling and high visual redundancy in active video perception pipelines. Comprehensive experiments demonstrate that our method achieves a favorable balance between accuracy and efficiency under strict causal constraints. We further integrate FuturePS with the AsynTemMap imaging system to validate its hardware feasibility. Despite these promising results, FuturePS has certain limitations. The anchor patch mechanism consumes a portion of the capture budget, which constrains the maximum achievable drop ratio. Besides, the two-stage capture paradigm may be inadequate for video capture at very high frame rates. Future work could explore incorporating question information to guide patch acquisition, or integrating reinforcement learning (RL) for dynamic spatiotemporal perception strategies. Furthermore, we plan to integrate the FuturePS sampler and the current capture prototype into a compact imaging system. We will also explore its deployment in consumer AIoT edge devices, such as smart glasses and consumer drones, where efficient active streaming video perception is essential, thus addressing the growing need for efficient computational strategies in the era of smart consumer electronics.
% \section*{Acknowledgments}
% This should be a simple paragraph before the References to thank those individuals and institutions who have supported your work on this article.
\bibliography{IEEEabrv,Reference}

@STRING{IEEE_J_CASVT      = "{IEEE} Trans. Circuits Syst. Video Technol."}

@STRING{IEEE_J_PAMI       = "{IEEE} Trans. Pattern Anal. Mach. Intell."}

@STRING{IEEE_J_CE         = "{IEEE} Trans. Consum. Electron."}

@STRING{IEEE_M_SP         = "{IEEE} Signal Process. Mag."}

@STRING{Nature_CE      = "Commun. Eng."}

@STRING{science_advance   = "Sci. Adv."}

@STRING{ECCV   = "Proc. Eur. Conf. Comput. Vis. (ECCV)"}

@STRING{CVPR  = "Proc. IEEE/CVF Conf. Comput. Vis. Pattern Recognit. (CVPR)"}

@STRING{ICCV  = "Proc. IEEE/CVF Int. Conf. Comput. Vis. (ICCV)"}

@STRING{NeurIPS  = "Proc. Adv. Neural Inf. Process. Syst. (NeurIPS)"}

@STRING{SIGGRAPH  = " Proc. ACM SIGGRAPH Conf. Papers"}

@STRING{Nature_human_behaviour  = "Nature Hum. Behav."}

@STRING{ACMMM_33rd  = "Proc. 33rd ACM Int. Conf. Multimedia"}

@STRING{EMNLP  = "Proc. Conf. Empirical Methods Natural Lang. Process."}

@STRING{Nature_comm  = "Nature Commun."}

@STRING{WACVW  = "Proc. IEEE/CVF Winter Conf. Appl. Comput. Vis. (WACV) Workshops"}

@STRING{NMI  = "Nature Mach. Intell."}

@STRING{MM_sys_16th  = "Proc. 16th ACM Multimedia Syst. Conf."}

@STRING{Theoretical_computer_science  = "Theor. Comput. Sci."}

@STRING{ICASSP  = "Proc. IEEE Int. Conf. Acoust., Speech Signal Process. (ICASSP)"}

@STRING{ISCA_51  = "Proc. ACM/IEEE 51st Annu. Int. Symp. Comput. Archit. (ISCA)"}

@IEEEtranBSTCTL{IEEEexample:BSTcontrol,
  CTLuse_forced_etal       = {yes},
  CTLmax_names_forced_etal = {6},
  CTLnames_show_etal       = {1},
  CTLdash_repeated_names   = {no}
}

@misc{dosovitskiy2020image,
      title={An Image is Worth 16x16 Words: Transformers for Image Recognition at Scale}, 
      author={Alexey Dosovitskiy and Lucas Beyer and Alexander Kolesnikov and Dirk Weissenborn and Xiaohua Zhai and Thomas Unterthiner and Mostafa Dehghani and Matthias Minderer and Georg Heigold and Sylvain Gelly and Jakob Uszkoreit and Neil Houlsby},
      year={2020},
      note={arXiv:2010.11929}
}

@misc{vaswani2017attention,
  title  = {Attention Is All You Need},
  author = {Ashish Vaswani and Noam Shazeer and Niki Parmar
            and Jakob Uszkoreit and Llion Jones and Aidan N. Gomez
            and Lukasz Kaiser and Illia Polosukhin},
  year   = {2017},
  note   = {arXiv:1706.03762}
}

@inproceedings{park2022k,
  title={K-centered patch sampling for efficient video recognition},
  author={Park, Seong Hyeon and Tack, Jihoon and Heo, Byeongho and Ha, Jung-Woo and Shin, Jinwoo},
  booktitle=ECCV,
  pages={160--176},
  year={2022}
}

@article{gonzalez1985clustering,
  title={Clustering to minimize the maximum intercluster distance},
  author={Gonzalez, Teofilo F},
  journal=Theoretical_computer_science,
  volume={38},
  pages={293--306},
  year={1985},
  publisher={Elsevier}
}

@inproceedings{choudhury2024don,
  title={Don't Look Twice: Faster Video Transformers with Run-Length Tokenization},
  author={Choudhury, Rohan and Zhu, Guanglei and Liu, Sihan and Niinuma, Koichiro and Kitani, Kris M and Jeni, L{\'a}szl{\'o} A},
  booktitle=NeurIPS,
  volume={37},
  year={2024},
  pages={28127--28149}
}

@inproceedings{hu2025sampl,
  title={{SAMPL}: Self-Attention Modelled Patch Learning for Efficient Visual Understanding},
  author={Hu, Zhiming and Khorasgani, Salar Hosseini and Ren, Weiming and Mohomed, Iqbal},
  booktitle=MM_sys_16th,
  year={2025},
  pages={159--169},
}

@inproceedings{rao2021dynamicvit,
  title={{DynamicViT}: Efficient vision transformers with dynamic token sparsification},
  author={Rao, Yongming and Zhao, Wenliang and Liu, Benlin and Lu, Jiwen and Zhou, Jie and Hsieh, Cho-Jui},
  booktitle=NeurIPS,
  volume={34},
  year={2021},
  pages={13937--13949}
}

@misc{liang2022not,
      title={Not All Patches are What You Need: Expediting Vision Transformers via Token Reorganizations}, 
      author={Youwei Liang and Chongjian Ge and Zhan Tong and Yibing Song and Jue Wang and Pengtao Xie},
      year={2022},
      note={arXiv:2202.07800},
}

@misc{bolya2022token,
      title={{Token Merging}: Your {ViT} But Faster}, 
      author={Daniel Bolya and Cheng-Yang Fu and Xiaoliang Dai and Peizhao Zhang and Christoph Feichtenhofer and Judy Hoffman},
      year={2022},
      note={arXiv:2210.09461},
}

@inproceedings{ryoo2021tokenlearner,
      title={{TokenLearner}: Adaptive Space-Time Tokenization for Videos}, 
      booktitle=NeurIPS,
      author={Michael S. Ryoo and AJ Piergiovanni and Anurag Arnab and Mostafa Dehghani and Anelia Angelova},
      volume = {34},
      year={2021},
      pages = {12786--12797},
}

@inproceedings{yang2025visionthink,
 title = {{VisionThink}: Smart and Efficient Vision Language Model via Reinforcement Learning},
 author = {Yang, Senqiao and Li, Junyi and Lai, Xin and Wu, Jinming and Li, Wei and MA, Zejun and Yu, Bei and Zhao, Hengshuang and Jia, Jiaya},
 booktitle = NeurIPS,
 volume = {38},
 year = {2025},
 pages = {95187--95227}
}

@inproceedings{chen2024image,
  title={An image is worth 1/2 tokens after layer 2: Plug-and-play inference acceleration for large vision-language models},
  author={Chen, Liang and Zhao, Haozhe and Liu, Tianyu and Bai, Shuai and Lin, Junyang and Zhou, Chang and Chang, Baobao},
  booktitle=ECCV,
  year={2024},
  pages={19--35}
}

@misc{ba2016layer,
      title={Layer Normalization}, 
      author={Jimmy Lei Ba and Jamie Ryan Kiros and Geoffrey E. Hinton},
      year={2016},
      note={arXiv:1607.06450},
}

@misc{hendrycks2016gaussian,
      title={Gaussian Error Linear Units ({GELUs})}, 
      author={Dan Hendrycks and Kevin Gimpel},
      year={2016},
      note={arXiv:1606.08415},
}

@inproceedings{deng2009imagenet,
  title={{ImageNet}: A large-scale hierarchical image database},
  author={Deng, Jia and Dong, Wei and Socher, Richard and Li, Li-Jia and Li, Kai and Fei-Fei, Li},
  booktitle=CVPR,
  year={2009},
  pages={248--255}
}

@inproceedings{goyal2017something,
  title={The ``Something Something'' video database for learning and evaluating visual common sense},
  author={Goyal, Raghav and Ebrahimi Kahou, Samira and Michalski, Vincent and Materzynska, Joanna and Westphal, Susanne and Kim, Heuna and Haenel, Valentin and Fruend, Ingo and Yianilos, Peter and Mueller-Freitag, Moritz and others},
  booktitle=ICCV,
  year={2017},
  pages={5842--5850}
}

@misc{kay2017kinetics,
      title={The {Kinetics} Human Action Video Dataset}, 
      author={Will Kay and Joao Carreira and Karen Simonyan and Brian Zhang and Chloe Hillier and Sudheendra Vijayanarasimhan and Fabio Viola and Tim Green and Trevor Back and Paul Natsev and Mustafa Suleyman and Andrew Zisserman},
      year={2017},
      note={arXiv:1705.06950},
}

@misc{soomro2012ucf101,
      title={{UCF101}: A Dataset of 101 Human Actions Classes From Videos in The Wild}, 
      author={Khurram Soomro and Amir Roshan Zamir and Mubarak Shah},
      year={2012},
      note={arXiv:1212.0402},
}

@inproceedings{fu2025video,
  title={{Video-MME}: The first-ever comprehensive evaluation benchmark of multi-modal {LLMs} in video analysis},
  author={Fu, Chaoyou and Dai, Yuhan and Luo, Yongdong and Li, Lei and Ren, Shuhuai and Zhang, Renrui and Wang, Zihan and Zhou, Chenyu and Shen, Yunhang and Zhang, Mengdan and others},
  booktitle=CVPR,
  year={2025},
  pages={24108--24118}
}

@inproceedings{lin2024streamingbench,
  author={Lin, Junming and Fang, Zheng and Chen, Chi and Cheng, Haoxuan and Wan, Zihao and Luo, Fuwen and Wang, Ziyue and Li, Peng and Liu, Yang and Sun, Maosong},
  booktitle=ICASSP, 
  title={StreamingBench: Assessing the Gap for {MLLMs} to Achieve Streaming Video Understanding}, 
  volume={},
  number={},
  year={2026},
  pages={12147--12151}
  }

@misc{zhang2410video,
      title={{LLaVA-Video}: Video Instruction Tuning With Synthetic Data}, 
      author={Yuanhan Zhang and Jinming Wu and Wei Li and Bo Li and Zejun Ma and Ziwei Liu and Chunyuan Li},
      year={2024},
      note={arXiv:2410.02713},
}

@inproceedings{liu2023visual,
  title={Visual instruction tuning},
  author={Liu, Haotian and Li, Chunyuan and Wu, Qingyang and Lee, Yong Jae},
  booktitle=NeurIPS,
  volume={36},
  year={2023},
  pages={34892--34916}
}

@misc{bai2023qwen,
      title={{Qwen-VL}: A Versatile Vision-Language Model for Understanding, Localization, Text Reading, and Beyond}, 
      author={Jinze Bai and Shuai Bai and Shusheng Yang and Shijie Wang and Sinan Tan and Peng Wang and Junyang Lin and Chang Zhou and Jingren Zhou},
      year={2023},
      note={arXiv:2308.12966},
}

@misc{li2024llava,
      title={{LLaVA-OneVision}: Easy Visual Task Transfer}, 
      author={Bo Li and Yuanhan Zhang and Dong Guo and Renrui Zhang and Feng Li and Hao Zhang and Kaichen Zhang and Peiyuan Zhang and Yanwei Li and Ziwei Liu and Chunyuan Li},
      year={2024},
      note={arXiv:2408.03326},
}

@misc{bai2025qwen3,
      title={{Qwen3-VL} Technical Report}, 
      author={Shuai Bai and Yuxuan Cai and Ruizhe Chen and Keqin Chen and Xionghui Chen and Zesen Cheng and Lianghao Deng and Wei Ding and Chang Gao and Chunjiang Ge and Wenbin Ge and Zhifang Guo and Qidong Huang and Jie Huang and Fei Huang and Binyuan Hui and Shutong Jiang and Zhaohai Li and Mingsheng Li and Mei Li and Kaixin Li and Zicheng Lin and Junyang Lin and Xuejing Liu and Jiawei Liu and Chenglong Liu and Yang Liu and Dayiheng Liu and Shixuan Liu and Dunjie Lu and Ruilin Luo and Chenxu Lv and Rui Men and Lingchen Meng and Xuancheng Ren and Xingzhang Ren and Sibo Song and Yuchong Sun and Jun Tang and Jianhong Tu and Jianqiang Wan and Peng Wang and Pengfei Wang and Qiuyue Wang and Yuxuan Wang and Tianbao Xie and Yiheng Xu and Haiyang Xu and Jin Xu and Zhibo Yang and Mingkun Yang and Jianxin Yang and An Yang and Bowen Yu and Fei Zhang and Hang Zhang and Xi Zhang and Bo Zheng and Humen Zhong and Jingren Zhou and Fan Zhou and Jing Zhou and Yuanzhi Zhu and Ke Zhu},
      year={2025},
      note={arXiv:2511.21631},
}

@misc{bai2025qwen25vl,
      title={{Qwen2.5-VL} Technical Report}, 
      author={Shuai Bai and Keqin Chen and Xuejing Liu and Jialin Wang and Wenbin Ge and Sibo Song and Kai Dang and Peng Wang and Shijie Wang and Jun Tang and Humen Zhong and Yuanzhi Zhu and Mingkun Yang and Zhaohai Li and Jianqiang Wan and Pengfei Wang and Wei Ding and Zheren Fu and Yiheng Xu and Jiabo Ye and Xi Zhang and Tianbao Xie and Zesen Cheng and Hang Zhang and Zhibo Yang and Haiyang Xu and Junyang Lin},
      year={2025},
      note={arXiv:2502.13923},
}

@misc{an2025llava,
  title={{LLaVA-OneVision-1.5}: Fully open framework for democratized multimodal training},
  author={An, Xiang and Xie, Yin and Yang, Kaicheng and Zhang, Wenkang and Zhao, Xiuwei and Cheng, Zheng and Wang, Yirui and Xu, Songcen and Chen, Changrui and Zhu, Didi and others},
  year={2025},
  note={arXiv:2509.23661},
}

@misc{shao2025tokens,
      title={A Survey of Token Compression for Efficient Multimodal Large Language Models}, 
      author={Kele Shao and Keda Tao and Kejia Zhang and Sicheng Feng and Mu Cai and Yuzhang Shang and Haoxuan You and Can Qin and Yang Sui and Huan Wang},
      year={2025},
      note={arXiv:2507.20198},
}

@misc{li2024videochat,
      title={{VideoChat-Flash}: Hierarchical Compression for Long-Context Video Modeling}, 
      author={Xinhao Li and Yi Wang and Jiashuo Yu and Xiangyu Zeng and Yuhan Zhu and Haian Huang and Jianfei Gao and Kunchang Li and Yinan He and Chenting Wang and Yu Qiao and Yali Wang and Limin Wang},
      year={2025},
      note={arXiv:2501.00574},
}

@inproceedings{liu2025hybrid,
  title={Hybrid-level instruction injection for video token compression in multi-modal large language models},
  author={Liu, Zhihang and Xie, Chen-Wei and Li, Pandeng and Zhao, Liming and Tang, Longxiang and Zheng, Yun and Liu, Chuanbin and Xie, Hongtao},
  booktitle=CVPR,
  year={2025},
  pages={8568--8578}
}

@inproceedings{yang2025topv,
  title={{TopV}: Compatible token pruning with inference time optimization for fast and low-memory multimodal vision language model},
  author={Yang, Cheng and Sui, Yang and Xiao, Jinqi and Huang, Lingyi and Gong, Yu and Li, Chendi and Yan, Jinghua and Bai, Yu and Sadayappan, Ponnuswamy and Hu, Xia and others},
  booktitle=CVPR,
  year={2025},
  pages={19803--19813}
}

@inproceedings{yang2025visionzip,
  title={{VisionZip}: Longer is better but not necessary in vision language models},
  author={Yang, Senqiao and Chen, Yukang and Tian, Zhuotao and Wang, Chengyao and Li, Jingyao and Yu, Bei and Jia, Jiaya},
  booktitle=CVPR,
  year={2025},
  pages={19792--19802}
}

@inproceedings{ren2024timechat,
  title={{TimeChat}: A time-sensitive multimodal large language model for long video understanding},
  author={Ren, Shuhuai and Yao, Linli and Li, Shicheng and Sun, Xu and Hou, Lu},
  booktitle=CVPR,
  year={2024},
  pages={14313--14323}
}

@inproceedings{yao2025timechat,
  title={{TimeChat-Online}: 80\% visual tokens are naturally redundant in streaming videos},
  author={Yao, Linli and Li, Yicheng and Wei, Yuancheng and Li, Lei and Ren, Shuhuai and Liu, Yuanxin and Ouyang, Kun and Wang, Lean and Li, Shicheng and Li, Sida and others},
  booktitle=ACMMM_33rd,
  year={2025},
  pages={10807--10816}
}

@inproceedings{liu2025video,
  title={Video compression commander: Plug-and-play inference acceleration for video large language models},
  author={Liu, Xuyang and Wang, Yiyu and Ma, Junpeng and Zhang, Linfeng},
  booktitle=EMNLP,
  year={2025},
  pages={1910--1924}
}

@article{wang2025emulating,
  title={Emulating human-like adaptive vision for efficient and flexible machine visual perception},
  author={Wang, Yulin and Yue, Yang and Yue, Yang and Wang, Huanqian and Jiang, Haojun and Han, Yizeng and Ni, Zanlin and Pu, Yifan and Shi, Minglei and Lu, Rui and others},
  journal=NMI,
  volume = {7},
  number = {11},
  pages={1804--1822},
  month={Nov.},
  year={2025},
  publisher={Nature Publishing Group UK London}
}

@inproceedings{gizdov2025seeing,
  title={Seeing more with less: human-like representations in vision models},
  author={Gizdov, Andrey and Ullman, Shimon and Harari, Daniel},
  booktitle=CVPR,
  year={2025},
  pages={4408--4417}
}

@inproceedings{kockwelp2025human,
  title={Human Gaze Improves Vision Transformers by Token Masking},
  author={Kockwelp, Jacqueline and Beckmann, Daniel and Risse, Benjamin},
  booktitle=WACVW,
  year={2025},
  pages={396--405}
}

@article{henderson2017meaning,
  title={Meaning-based guidance of attention in scenes as revealed by meaning maps},
  author={Henderson, John M and Hayes, Taylor R},
  journal=Nature_human_behaviour,
  volume={1},
  number={10},
  pages={743--747},
  month={Oct.},
  year={2017},
  publisher={Nature Publishing Group UK, London}
}

@article{hanning2023dissociable,
  title={Dissociable roles of human frontal eye fields and early visual cortex in presaccadic attention},
  author={Hanning, Nina M and Fern{\'a}ndez, Antonio and Carrasco, Marisa},
  journal=Nature_comm,
  volume={14},
  number={1},
  pages={5381},
  month={Sept.},
  year={2023},
  publisher={Nature Publishing Group UK, London}
}

@article{sperling1978attention,
  title={The attention operating characteristic: Examples from visual search},
  author={Sperling, George and Melchner, Melvin J},
  journal={Science},
  volume={202},
  number={4365},
  pages={315--318},
  month={Oct.},
  year={1978},
  publisher={American Association for the Advancement of Science}
}

@article{moore2003selective,
  title={Selective gating of visual signals by microstimulation of frontal cortex},
  author={Moore, Tirin and Armstrong, Katherine M},
  journal={Nature},
  volume={421},
  number={6921},
  pages={370--373},
  month={Jan.},
  year={2003},
  publisher={Nature Publishing Group UK, London}
}

@article{wolfe2017five,
  title={Five factors that guide attention in visual search},
  author={Wolfe, Jeremy M and Horowitz, Todd S},
  journal=Nature_human_behaviour,
  volume={1},
  number={3},
  pages={0058},
  month={Mar.},
  year={2017},
  publisher={Nature Publishing Group UK, London}
}

@article{gallego2020event,
  title={Event-based vision: A survey},
  author={Gallego, Guillermo and Delbr{\"u}ck, Tobi and Orchard, Garrick and Bartolozzi, Chiara and Taba, Brian and Censi, Andrea and Leutenegger, Stefan and Davison, Andrew J and Conradt, J{\"o}rg and Daniilidis, Kostas and others},
  journal=IEEE_J_PAMI,
  volume={44},
  number={1},
  pages={154--180},
  month={Jan.},
  year={2022},
  publisher={IEEE}
}

@inproceedings{xiao2026policy,
author = {Xiao, Howard and Ackermann, Jan and Deng, Boyang and Wetzstein, Gordon},
title = {Policy-based Foveated Imaging and Perception},
booktitle = SIGGRAPH,
articleno = {87},
type = {Art. no.},
paper = {87},
year = {2026},
pages = {1--11}
}

@inproceedings{feng2024blisscam,
  author={Feng, Yu and Ma, Tianrui and Zhu, Yuhao and Zhang, Xuan},
  booktitle=ISCA_51, 
  title={{BlissCam}: Boosting Eye Tracking Efficiency with Learned In-Sensor Sparse Sampling}, 
  year={2024},
  pages={1262-1277}
}

@article{mait2018computational,
author = {Joseph N. Mait and Gary W. Euliss and Ravindra A. Athale},
journal = {Adv. Opt. Photon.},
title = {Computational imaging},
volume = {10},
number = {2},
pages = {409--483},
month = {Jun.},
year = {2018},
}

@inproceedings{yang2025egolife,
  author={Yang, Jingkang and Liu, Shuai and Guo, Hongming and Dong, Yuhao and Zhang, Xiamengwei and Zhang, Sicheng and Wang, Pengyun and Zhou, Zitang and Xie, Binzhu and Wang, Ziyue and Ouyang, Bei and Lin, Zhengyu and Cominelli, Marco and Cai, Zhongang and Li, Bo and Zhang, Yuanhan and Zhang, Peiyuan and Hong, Fangzhou and Widmer, Joerg and Gringoli, Francesco and Yang, Lei and Liu, Ziwei},
  booktitle=CVPR, 
  title={{EgoLife}: Towards Egocentric Life Assistant}, 
  year={2025},
  pages={28885-28900}
}

@article{patney2016foveated,
author = {Patney, Anjul and Salvi, Marco and Kim, Joohwan and Kaplanyan, Anton and Wyman, Chris and Benty, Nir and Luebke, David and Lefohn, Aaron},
journal = {ACM Trans. Graph.},
title = {Towards foveated rendering for gaze-tracked virtual reality},
volume = {35},
number = {6},
issn = {0730-0301},
month = {Dec.},
year = {2016},
note    = {Art. no. 179}
}

@ARTICLE{gong2026wireless,
  author={Gong, Yan and Chu, Zheng and Zhu, Zhengyu and Xiao, Pei and Zeng, Ming and Wang, Yi and Pandey, Hari and Hou, Jingrui},
  journal=IEEE_J_CE, 
  title={Wireless Vision-Centered Semantic Communication for Smart City Environment: Pretrained Network and Quantization}, 
  volume={72},
  number={1},
  pages={2383-2398},
  month={Feb.},
  year={2026}
}

@ARTICLE{wan2024semantic,
  author={Wan, Zhiping and Liu, Shaojiang and Xu, Zhiming and Ni, Weichuan and Chen, Zhaoqi and Wang, Feng},
  journal=IEEE_J_CE, 
  title={Semantic Communication Method Based on Compression Ratio Optimization for Vision Tasks in the Artificial Intelligence of Things}, 
  volume={70},
  number={2},
  pages={4934-4944},
  month={May},
  year={2024}
}

@ARTICLE{lokumarambage2026edge,
  author={Lokumarambage, Maheshi and Sivalingam, Thushan and Rezaei, Hossein and Rajatheva, Nandana and Fernando, Anil},
  journal=IEEE_J_CE, 
  title={Edge Computing-Based Vector Quantized Semantic Communication System for Wireless Image Transmission}, 
  volume={72},
  number={3},
  pages={5661-5670},
  month={Aug.},
  year={2026}
}

@ARTICLE{li2024tokenTracking,
  author={Li, Chuang and Peng, Yujie and Liu, Gang and Li, Yangfan and Yang, Xulei and Chen, Cen},
  journal=IEEE_J_CE, 
  title={Efficient Vision Transformer for Human-Centric {AIoT} Applications Through Token Tracking Assignment}, 
  volume={70},
  number={1},
  pages={1029-1039},
  month={Feb.},
  year={2024}
}

@ARTICLE{cui2026edgecloud,
  author={Cui, Yingjie and Chen, Yong and Zhou, Hange and Jiang, Zhonglin and Rong, Huan and Chen, Zhongfeng and Lu, Zhenyu},
  journal=IEEE_J_CE, 
  title={Efficient Edge-Cloud Collaboration via Token Pruning and Quantized Feature Transmission for Consumer Electronics and Intelligent Vehicles}, 
  volume={72},
  number={3},
  pages={6817-6830},
  month={Aug.},
  year={2026}
}

@ARTICLE{sun2022perceptual,
  author={Sun, Xuebin and Wang, Miaohui and Lin, Rongfu and Sun, Yuxiang and Cheng, Shing Shin},
  journal=IEEE_J_CE, 
  title={Deep-Learned Perceptual Quality Control for Intelligent Video Communication}, 
  volume={68},
  number={4},
  pages={354-365},
  month={Nov.},
  year={2022}
}

@inproceedings{tong2022videomae,
  title={{VideoMAE}: Masked autoencoders are data-efficient learners for self-supervised video pre-training},
  author={Tong, Zhan and Song, Yibing and Wang, Jue and Wang, Limin},
  booktitle=NeurIPS,
  volume={35},
  year={2022},
  pages={10078--10093}
}

@inproceedings{bao2024temporal,
  title={Temporal-mapping photography for event cameras},
  author={Bao, Yuhan and Sun, Lei and Ma, Yuqin and Wang, Kaiwei},
  booktitle=ECCV,
  pages={55--72},
  year={2024}
}

@article{sullivan2012overview,
  title={Overview of the high efficiency video coding ({HEVC}) standard},
  author={Sullivan, Gary J and Ohm, Jens-Rainer and Han, Woo-Jin and Wiegand, Thomas},
  journal=IEEE_J_CASVT,
  volume={22},
  number={12},
  pages={1649--1668},
  month={Dec.},
  year={2012},
  publisher={IEEE}
}

@article{zhang2025distinct,
  title={Distinct attentional characteristics of neurons with visual feature coding in the primate brain},
  author={Zhang, Jie and Cao, Runnan and Zhu, Xiaocang and Zhou, Huihui and Wang, Shuo},
  journal=science_advance,
  volume={11},
  number={12},
  pages={eadq0332},
  month={Mar.},
  year={2025},
  publisher={American Association for the Advancement of Science}
}

@article{yuan2021snapshot,
  title={Snapshot compressive imaging: Theory, algorithms, and applications},
  author={Yuan, Xin and Brady, David J and Katsaggelos, Aggelos K},
  journal=IEEE_M_SP,
  volume={38},
  number={2},
  pages={65--88},
  month={Mar.},
  year={2021},
  publisher={IEEE}
}

@article{baoAsynchronousTemporalMapping2026,
  title = {Asynchronous Temporal Mapping for High-Dynamic-Range Video and Hardware-Level Privacy with Event Cameras},
  author = {Bao, Yuhan and Shi, Hao and Zhai, Jiajun and Wang, Kaiwei},
  year = 2026,
  month = may,
  journal = Nature_CE,
  volume = {5},
  number = {1},
  pages = {136},
  issn = {2731-3395},
  doi = {10.1038/s44172-026-00687-4},
  urldate = {2026-07-27},
}
\bibliographystyle{IEEEtran}

\end{document}